\documentclass{article}

\usepackage{microtype}
\usepackage{graphicx}
\usepackage{subcaption}
\usepackage{booktabs} % for professional tables

\usepackage{hyperref}

\usepackage[preprint]{icml2027}

\makeatletter
\global\icml@noticeprintedtrue
\makeatother
\icmltitlerunning{Planning on the Gaussian Shell of LeWorldModel}
\usepackage{xcolor}
\usepackage{amsmath}
\usepackage{amssymb}
\usepackage{mathtools}
\usepackage{amsthm}

\usepackage[capitalize,noabbrev]{cleveref}

\theoremstyle{plain}
\newtheorem{theorem}{Theorem}[section]
\newtheorem{proposition}[theorem]{Proposition}

\theoremstyle{definition}

\theoremstyle{remark}

\usepackage[textsize=tiny]{todonotes}

\icmltitlerunning{Submission and Formatting Instructions for ICML 2027}

\begin{document}

\twocolumn[{
  \icmltitle{LeShell: Planning on the Gaussian Shell of LeWorldModel}

  \begin{center}
    \textbf{\href{https://johnnyboy1013.github.io/}{\textcolor{black}{Kai Lv}}}\textsuperscript{1}
    \qquad
    \textbf{\href{https://hengfan2010.github.io/}{\textcolor{black}{Heng Fan}}}\textsuperscript{2}
    \qquad
    \textbf{\href{https://xingpingdong.github.io/}{\textcolor{black}{Xingping Dong}}}\textsuperscript{1,\ensuremath{\dagger}}
    \par\vspace{4pt}

    \textsuperscript{1}School of Computer Science, Wuhan University
    \par\vspace{2pt}
    \textsuperscript{2}Department of Computer Science and Engineering, University of North Texas
    \par\vspace{3pt}

    \texttt{\{kailv1013, xingpingdong\}@whu.edu.cn}
    \par\vspace{2pt}

    {\small \textsuperscript{\ensuremath{\dagger}}Corresponding author}
    \par\vspace{5pt}

    {\small
      \textbf{Project Page:}
      \href{https://johnnyboy1013.github.io/leshell-project/}
      {\texttt{johnnyboy1013.github.io/leshell-project/}}
      \qquad
      \textbf{Code:}
      \href{https://github.com/JohnnyBoy1013/LeShell}
      {\texttt{github.com/JohnnyBoy1013/LeShell}}
    }
  \end{center}

  \icmlkeywords{World Models, Latent Planning, LeWorldModel, Machine Learning}
  \vskip 0.25in
}]

\begin{abstract}
LeWorldModel (LeWM) uses SIGReg to regularize visual embeddings toward a standard isotropic Gaussian, stabilizing latent dynamics. In high dimensions, embeddings concentrate on a thin Gaussian shell of radius $\sqrt{d_z}$. Distant states are nearly orthogonal, so ambient $\ell_2$ distances plateau near $\sqrt{2d_z}$ and static angular distances saturate. We find that temporal progress remains recoverable from frozen embeddings even on this plateau. Building on this finding, we introduce \textbf{LeShell}, an offline latent planner for frozen single-step LeWM that requires no world-model retraining, rewards, or online interaction. LeShell leverages the goal-directed information retained in frozen embeddings to learn both action proposals and progress estimates from the same offline trajectories. \textbf{Action-Proposal Beam Search} uses a goal-conditioned Gaussian mixture $\pi_\theta$ to expand candidate trajectories in groups under a fixed budget. \textbf{Progress-Aware Guidance} uses a remaining-step estimator $V_\phi$ for far-field pruning and ambient $\ell_2$ distance for terminal alignment. Across all four LeWM benchmarks, LeShell improves mean closed-loop success over LeWM + CEM by $14.6$--$38.3$ percentage points and achieves a $49.3\times$ planning speedup ($7.0$\,ms). As goal offsets increase, LeShell maintains high success rates and widens its lead over recent learned planners.
\end{abstract}

\section{Introduction}
\label{sec:intro}

\begin{figure*}[t]
    \centering
    \includegraphics[width=\textwidth]{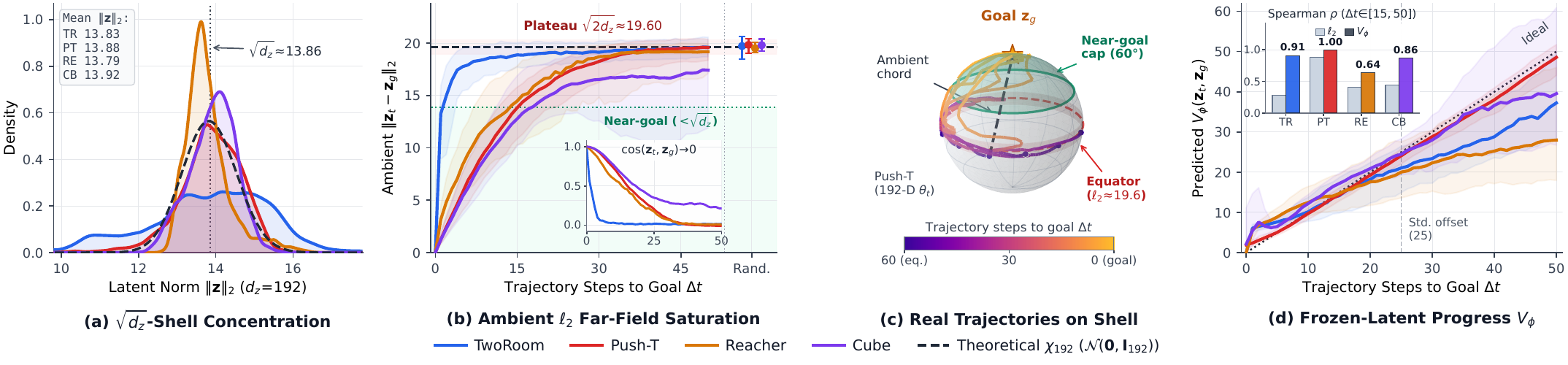}
    \caption{\textbf{Gaussian-shell geometry of frozen LeWorldModel latents across all four benchmarks ($d_z = 192$).}
    \textbf{(a)}~Empirical embedding norms $\|\mathbf{z}\|_2$ concentrate tightly around the shell radius $\sqrt{d_z} \approx 13.86$.
    \textbf{(b)}~Ambient $\ell_2$ distance increases monotonically near the goal ($<\sqrt{d_z}$) but flattens near the orthogonal plateau $\sqrt{2d_z} \approx 19.60$ as $\cos(\mathbf{z}_t, \mathbf{z}_g) \to 0$ (inset), matching cross-episode random pairs.
    \textbf{(c)}~Real Push-T trajectories projected onto the shell with exact $192$-D polar angles $\theta_t$: distant states travel along the orthogonal equator before entering the near-goal cap.
    \textbf{(d)}~Held-out predictions of a lightweight readout $V_\phi(\mathbf{z}_t, \mathbf{z}_g)$ trained from offline hindsight pairs over frozen LeWM latents, recovering far-field progress ordering ($\Delta t \in [15, 50]$, Spearman $\rho = 0.64$--$1.00$ vs.\ $0.28$--$0.88$ for $\ell_2$; inset).}
    \label{fig:shell}
\end{figure*}

Preventing representation collapse is a central challenge in visual world models learned end-to-end from pixels~\citep{lecun2022path,sobal2025pldm,zhou2025dinowm}.
LeWorldModel (LeWM)~\citep{maes2026lewm} addresses this through SIGReg~\citep{balestriero2025lejepa}, an explicit regularizer that pulls encoded latent states $\mathbf{z} \in \mathbb{R}^{d_z}$ toward a standard isotropic Gaussian $\mathcal{N}(\mathbf{0}, \mathbf{I}_{d_z})$, enabling stable multi-step prediction without target encoders or stop-gradient heuristics.
In high dimensions, however, isotropic Gaussians exhibit sharp measure concentration~\citep{vershynin2018high}: for $d_z = 192$, state norms cluster tightly around the Gaussian shell of radius $\sqrt{d_z} \approx 13.86$ (Figure~\ref{fig:shell}a, with empirical task means between $13.79$ and $13.92$ across all four benchmarks).
Temporally decorrelated states far from the goal are nearly orthogonal ($\cos(\mathbf{z}_t, \mathbf{z}_g) \to 0$), and their ambient $\ell_2$ distances concentrate near the orthogonal plateau $\sqrt{2d_z} \approx 19.60$ (random-pair medians $19.51$--$19.83$). Near the goal, however, ambient $\ell_2$ distance remains informative of task progress, decreasing as fewer steps remain (Figure~\ref{fig:shell}b--c).

This Gaussian-shell geometry imposes a fundamental constraint on latent planning.
As distant states on the shell become nearly orthogonal, the angle between them approaches $90^\circ$.
Like ambient $\ell_2$ distance, continuous angular measures such as cosine distance tend to saturate in the far field.
Crucially, however, this saturation plateau does not mean that frozen LeWM embeddings degenerate into uninformative noise.
To test whether recoverable progress information persists inside the plateau, we fit a lightweight readout regressor $V_\phi$ over completely frozen LeWM latents using step intervals $\Delta t$ of hindsight pairs $(t, g)$ from offline trajectories~\citep{andrychowicz2017her}.
On held-out trajectories, even inside the far-field region where ambient $\ell_2$ flattens ($\Delta t \in [15, 50]$, Spearman $\rho = 0.28$--$0.88$), this readout still recovers clear, monotonic progress directly from the frozen states (Spearman $\rho = 0.64$--$1.00$, Figure~\ref{fig:shell}d).
These results suggest that the frozen embeddings retain the temporal structure of progress even on the plateau, where such static geometric measures struggle to capture it fully.
(See also \citealp{zhao2026dualwm} and \citealp{singh2026objective} for concurrent analyses.)

This finding motivates two complementary ways to exploit the goal-directed information retained in frozen embeddings.
Even in the far field where ambient $\ell_2$ distance saturates, a planner can condition directly on state and goal embeddings to learn both how to act toward the goal and how to evaluate progress along candidate trajectories.
For each hindsight state--goal pair, the executed action and remaining step count provide supervision for these two objectives, respectively.
Building on this unified view without modifying frozen LeWM weights or requiring rewards or online interaction, we introduce \textbf{LeShell}, a latent planning framework that extracts both search direction and progress evaluation from offline trajectories through two complementary modules:
(1)~\textbf{Action-Proposal Beam Search}, where a goal-conditioned Gaussian-mixture proposal $\pi_\theta$ trained on offline hindsight actions directs a fixed-budget grouped beam search---expanding multiple root branches and pruning independently within each branch---substantially reducing predictor calls while improving task success; and
(2)~\textbf{Progress-Aware Guidance}, which prunes intermediate search depths with $V_\phi$ to navigate the far-field saturation plateau and uses ambient $\ell_2$ for terminal alignment whenever endpoints enter the $\sqrt{d_z}$ neighborhood.

\begin{figure}[t]
    \centering
    \includegraphics[width=\columnwidth]{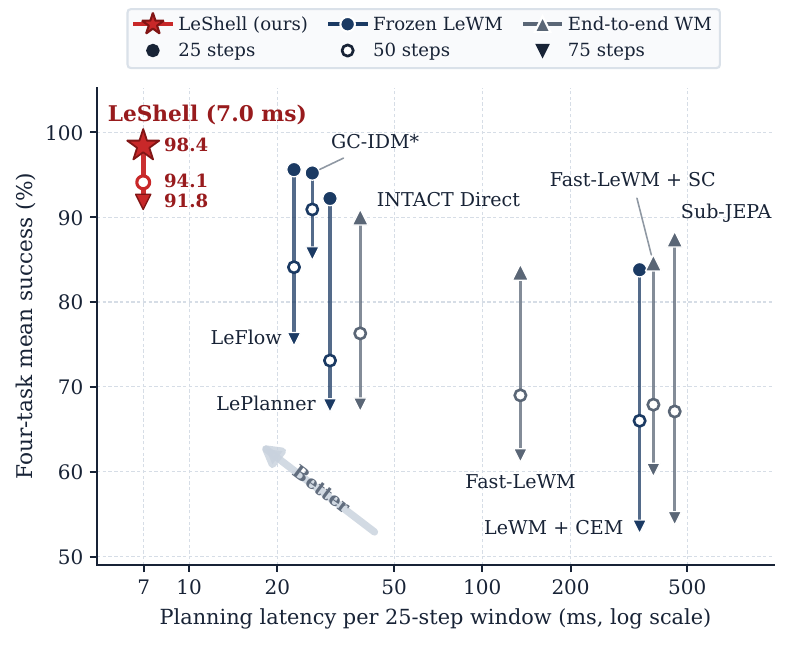}
    \caption{\textbf{Closed-loop success and latency for selected world-model methods.}
    Each vertical line connects a method's four-task mean success rates at goal offsets of 25, 50, and 75 steps. Planning latency is measured per 25-step window.}
    \label{fig:baseline-summary}
\end{figure}

We evaluate LeShell across all four LeWM benchmarks: TwoRoom~\citep{maes2026lewm}, Push-T~\citep{chi2023diffusion}, Reacher~\citep{tassa2018dmcontrol}, and OGBench-Cube~\citep{park2025ogbench}.
At the standard $25$-step goal offset, LeShell reaches \textbf{98.4 $\pm$ 1.1\%} closed-loop success using only $116$ predictor calls per decision in \textbf{7.0\,ms} mean planning time, achieving a $49.3\times$ speedup and improving success by $14.6$ percentage points over LeWM + CEM ($83.8\%$, $343.7$\,ms).
Without retraining, LeShell sustains \textbf{94.1 $\pm$ 0.9\%} and \textbf{91.8 $\pm$ 1.7\%} at $2\times$ ($50$-step) and $3\times$ ($75$-step) extended goal offsets (Figure~\ref{fig:baseline-summary}), substantially outperforming sampling optimizers~\citep{rubinstein1997cem,pinneri2021icem}, recent frozen-LeWM planners and amortized controllers~\citep{huang2026leflow,bansal2026leplanner,nguyen2026gcidm}, and end-to-end modified world models~\citep{zhao2026subjepa,gao2026fastlewm,sun2026intact}.
Our main contributions are:
\begin{itemize}
    \setlength{\itemsep}{3pt}
    \setlength{\parsep}{0pt}
    \item \textbf{Geometry-grounded Progress-Aware Guidance}: Analyzing how high-dimensional Gaussian-shell concentration constrains latent planning, we show that all such static angular distances approach their respective orthogonal limits in the far field while frozen LeWM embeddings retain recoverable temporal progress, and derive the $60^\circ$-cap radius $\sqrt{d_z}$ (independent-Gaussian tail $< 5.6\times 10^{-10}$ at $d_z = 192$) as a conservative, parameter-free sufficient criterion to restore exact ambient $\ell_2$ alignment without world-model retraining.
    \item \textbf{Action-Proposal Beam Search over frozen LeWM}: We formulate a fixed-budget grouped beam search guided by a goal-conditioned Gaussian-mixture action proposal $\pi_\theta$ trained offline. By grouping trajectories by their first action and pruning each group independently, LeShell plans in $116$ predictor calls per round ($1/388$ of CEM) with branch-free fixed tensor shapes and $7.0$\,ms mean planning latency.
    \item \textbf{Planning Performance and Execution Efficiency.} LeShell achieves the highest mean closed-loop success across the four benchmarks at every goal offset and the lowest mean latency among world-model planners at the standard offset. At twice and three times the planning horizon, LeShell maintains over $90\%$ mean success and uses the fewest environment steps on average with the same per-round search budget.
\end{itemize}

\section{Preliminaries and Gaussian-Shell Geometry}
\label{sec:prelim}

\subsection{Frozen LeWorldModel and Latent Planning Setup}
\label{sec:setup}

At predictor step $k$, given an image observation $\mathbf{o}_k \in \mathcal{O}$ and action $\mathbf{u}_k \in \mathbb{R}^{d_u}$, the frozen LeWorldModel (LeWM)~\citep{maes2026lewm} with parameters $\psi$ consists of an encoder $E_\psi$ and a latent predictor $P_\psi$:
\begin{equation}
    \mathbf{z}_k = E_\psi(\mathbf{o}_k) \in \mathbb{R}^{d_z},
    \qquad
    \hat{\mathbf{z}}_{k+1} = P_\psi(\mathbf{z}_k, \mathbf{u}_k) \in \mathbb{R}^{d_z}.
    \label{eq:lewm-pred}
\end{equation}
Under model predictive control (MPC), starting from the current latent $\mathbf{z}_0 = E_\psi(\mathbf{o}_0)$ and goal latent $\mathbf{z}_g = E_\psi(\mathbf{o}_g)$, the planner rolls out $H$ predictor steps in the frozen world model to select an action sequence $\mathbf{u}_{0:H-1}$, executes it in the environment, and replans in closed loop from the updated observation until reaching the goal or exhausting the step budget.
Standard latent planning scores candidate rollouts by ambient $\ell_2$ distance to the goal, $\|\hat{\mathbf{z}} - \mathbf{z}_g\|_2$ (e.g., minimizing terminal distance $\|\hat{\mathbf{z}}_H - \mathbf{z}_g\|_2$ in the default LeWM pipeline).
We next examine how Gaussian-shell geometry gives rise to the far-field $\ell_2$ plateau and what this implies for ranking candidate trajectories.

\subsection{Measure Concentration on the Gaussian Shell}
\label{sec:shell-geom}

To prevent representation collapse, LeWM applies SIGReg~\citep{balestriero2025lejepa}, pulling the marginal distribution of encoded states toward an isotropic Gaussian $\mathcal{N}(\mathbf{0}, \mathbf{I}_{d_z})$.
Modeling temporally distant, decorrelated state pairs through the independent-Gaussian baseline $\mathbf{z}, \mathbf{z}_g \stackrel{\mathrm{i.i.d.}}{\sim} \mathcal{N}(\mathbf{0}, \mathbf{I}_{d_z})$, high-dimensional measure concentration~\citep{vershynin2018high} yields three geometric properties (visualized in Figure~\ref{fig:shell-geom}):

\begin{figure}[t]
    \centering
    \includegraphics[width=\columnwidth,height=.52\textheight,keepaspectratio]{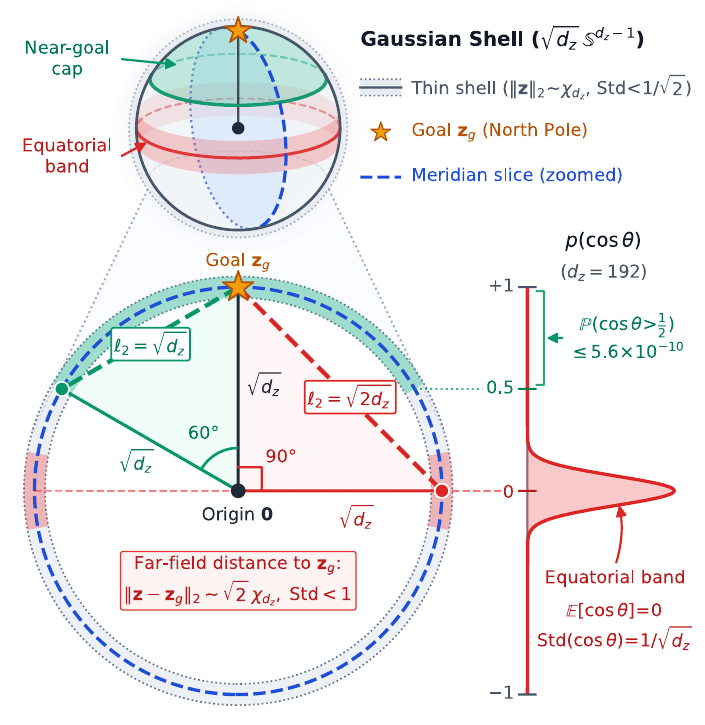}
    \caption{\textbf{Geometric illustration of Proposition~\ref{prop:shell} on the Gaussian shell $\sqrt{d_z}\mathbb{S}^{d_z-1}$.}
    A zoomed meridian cross-section through the origin $\mathbf{0}$ and goal $\mathbf{z}_g$ contrasts the $90^\circ$ orthogonal equator ($\ell_2 = \sqrt{2d_z}$, far-field distance $\|\mathbf{z}-\mathbf{z}_g\|_2 \sim \sqrt{2}\,\chi_{d_z}$) with the $60^\circ$ near-goal cap ($\ell_2 < \sqrt{d_z}$, $\cos\theta > \tfrac{1}{2}$), aligned with the $d_z = 192$ marginal density $p(\cos\theta)$ of independent states.}
    \label{fig:shell-geom}
\end{figure}

\begin{proposition}[Gaussian-Shell Geometry]
\label{prop:shell}
Let $\mathbf{z}, \mathbf{z}_g \stackrel{\mathrm{i.i.d.}}{\sim} \mathcal{N}(\mathbf{0}, \mathbf{I}_{d_z})$ with angle $\theta$ between them ($\cos\theta = \langle \mathbf{z}, \mathbf{z}_g \rangle / (\|\mathbf{z}\|_2 \|\mathbf{z}_g\|_2)$).
Then:
\begin{enumerate}
    \item \textbf{Thin Gaussian shell:} State norms concentrate on a thin hyperspherical shell around $\sqrt{d_z}\mathbb{S}^{d_z-1}$ with radial standard deviation below $1/\sqrt{2}$, following a chi distribution:
    \begin{equation}
        \|\mathbf{z}\|_2 \sim \chi_{d_z},
        \qquad
        \operatorname{Std}(\|\mathbf{z}\|_2) < \frac{1}{\sqrt{2}}.
        \label{eq:shell-norm}
    \end{equation}
    \item \textbf{Orthogonal far-field plateau:} Independent states (modeling far-field decorrelated pairs) cluster near the orthogonal equator relative to $\mathbf{z}_g$ ($\cos\theta = 0$, $\theta = \pi/2$) with cosine standard deviation $1/\sqrt{d_z}$; correspondingly, their ambient $\ell_2$ distance to $\mathbf{z}_g$ follows a scaled chi distribution around $\sqrt{2d_z}$ with standard deviation below~$1$:
    \begin{equation}
        \begin{aligned}
            &\mathbb{E}[\cos\theta] = 0, \quad \operatorname{Std}(\cos\theta) = \frac{1}{\sqrt{d_z}}, \\
            &\|\mathbf{z} - \mathbf{z}_g\|_2 \sim \sqrt{2}\,\chi_{d_z}, \quad \operatorname{Std}(\|\mathbf{z} - \mathbf{z}_g\|_2) < 1.
        \end{aligned}
        \label{eq:shell-plateau}
    \end{equation}
    \item \textbf{Near-goal spherical cap:} On the $\sqrt{d_z}$-shell, the single-radius region $\|\mathbf{z} - \mathbf{z}_g\|_2 < \sqrt{d_z}$ is the $60^\circ$ spherical cap ($\cos\theta > \tfrac{1}{2}$), which independent states enter with exponentially vanishing probability (below $5.6 \times 10^{-10}$ at $d_z = 192$):
    \begin{equation}
        \mathbb{P}\!\left(\cos\theta > \tfrac{1}{2}\right) \le \left(\tfrac{4}{5}\right)^{\frac{d_z - 1}{2}}.
        \label{eq:cap-tail}
    \end{equation}
\end{enumerate}
\end{proposition}
\noindent\textit{Proof.} Deferred to Appendix~\ref{app:shell-proof}.

\begin{figure*}[!t]
    \centering
    \includegraphics[width=\textwidth]{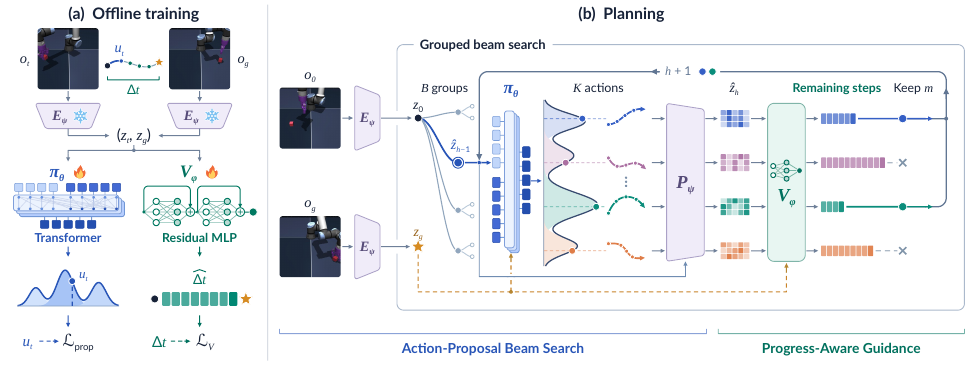}
    \caption{\textbf{Offline training and planning in LeShell.}
    \textbf{(a)}~On the same offline trajectories, $\pi_\theta$ learns from recorded actions and $V_\phi$ from the remaining steps to the goal.
    \textbf{(b)}~LeWM predicts the next state for each action proposed by $\pi_\theta$. At intermediate depths, each group retains the $m$ trajectories with the lowest remaining-step estimates from $V_\phi$.}
    \label{fig:method}
\end{figure*}

\paragraph{Empirical verification.}
Held-out trajectories from the four official frozen LeWM checkpoints (Figure~\ref{fig:shell}a--c) closely match Proposition~\ref{prop:shell}: embedding norms cluster around $\sqrt{192} \approx 13.86$, cross-episode random-pair $\ell_2$ medians match the $\sqrt{384} \approx 19.60$ plateau, and $\cos(\mathbf{z}_t, \mathbf{z}_g) \to 0$ along distant trajectory segments.

\paragraph{Implications for latent planning.}
By Properties~1--2, distant candidate rollouts cluster near the orthogonal equator and crowd ambient $\ell_2$ around the $\sqrt{2d_z}$ plateau. More generally, on a fixed-radius hypersphere, ambient $\ell_2$, cosine distance $1-\cos\theta$, and spherical angle $\theta$ are all continuous, strictly increasing functions of the angle. Consequently, all such static geometric measures saturate as $\cos\theta \to 0$ and induce identical candidate rankings.
The saturation of static geometric distances, however, does not preclude learning goal-directed actions and temporal progress directly from frozen state and goal embeddings.
Meanwhile, Property~3 shows that under the independent-Gaussian baseline, the probability that the angle between two states is less than $60^\circ$ is negligible ($< 5.6 \times 10^{-10}$ at $d_z = 192$).
Based on this geometric property, we adopt the chord length $\sqrt{d_z}$ corresponding to the $60^\circ$ spherical cap as a terminal switching threshold that requires no task-specific tuning.
Whenever a predicted endpoint satisfies $\|\hat{\mathbf{z}}-\mathbf{z}_g\|_2<\sqrt{d_z}$, the planner switches to latent $\ell_2$ distance for terminal trajectory selection.

\section{Method: LeShell}
\label{sec:method}

Although geometric distances saturate in the far field (Section~\ref{sec:prelim}), temporal progress remains recoverable from frozen embeddings (Figure~\ref{fig:shell}d).
To exploit the goal-directed information retained in these embeddings, \textbf{LeShell} learns to propose actions and assess trajectory progress from the same offline trajectories $\mathcal{D}$ (Figure~\ref{fig:method}).
For each hindsight state--goal pair $(t,g)$ with $g>t$, the executed action $\mathbf{u}_t$ supervises the goal-conditioned action proposal $\pi_\theta$, while the remaining step count $\Delta t(t,g)$ supervises the estimator $V_\phi$.
During planning, $\pi_\theta$ directs expansion and $V_\phi$ guides pruning.
Near the goal, LeShell switches back to ambient $\ell_2$ for terminal alignment.
LeWM remains frozen throughout, with no rewards or online interaction required.
Appendix~\ref{app:impl} provides implementation details.

\begin{table*}[!t]
    \centering
    \caption{Closed-loop success (mean $\pm$ std \% over 5 seeds, 1,000 episodes per offset) on TwoRoom (TR), Push-T (PT), Reacher (RE), and OGBench-Cube (CB), their four-task average (Avg.), and mean decision time per 25-step window at the standard offset. \textbf{Bold} and \underline{underline} indicate the best and second-best success rates in each column.}
    \label{tab:main-results}
    \begingroup
    \newcommand{\pmv}[2]{#1{\tiny$\pm$#2}}
    \newcommand{\pmvb}[2]{\textbf{#1}{\tiny$\pm$#2}}
    \newcommand{\pmvu}[2]{\underline{#1}{\tiny$\pm$#2}}
    \scriptsize
    \setlength{\tabcolsep}{2.0pt}
    \resizebox{\textwidth}{!}{%
    \begin{tabular}{@{}lcccc@{\hspace{3pt}}c@{\hspace{5pt}}cccc@{\hspace{3pt}}c@{\hspace{5pt}}cccc@{\hspace{3pt}}c@{\hspace{5pt}}c@{}}
        \toprule
        & \multicolumn{5}{c}{25-step (1$\times$)} & \multicolumn{5}{c}{50-step (2$\times$)} & \multicolumn{5}{c}{75-step (3$\times$)} & Time \\
        \cmidrule(lr){2-6} \cmidrule(lr){7-11} \cmidrule(lr){12-16}
        Method & TR & PT & RE & CB & Avg. & TR & PT & RE & CB & Avg. & TR & PT & RE & CB & Avg. & (ms) \\
        \midrule
        Random & \pmv{24.0}{1.4} & \pmv{5.2}{2.7} & \pmv{12.0}{4.7} & \pmv{47.6}{3.8} & \pmv{22.2}{1.8} & \pmv{8.8}{3.0} & \pmv{1.6}{0.9} & \pmv{10.0}{3.2} & \pmv{38.4}{9.5} & \pmv{14.7}{2.8} & \pmv{2.4}{1.7} & \pmv{0.8}{1.8} & \pmv{11.6}{3.6} & \pmv{39.2}{7.4} & \pmv{13.5}{2.5} & 0.02 \\
        \midrule
        \multicolumn{17}{@{}l}{\emph{End-to-end modified world models (official pretrained weights)}} \\
        Fast-LeWM & \pmv{92.0}{2.0} & \pmv{88.0}{2.0} & \pmv{81.6}{3.8} & \pmv{72.4}{6.2} & \pmv{83.5}{2.5} & \pmv{74.4}{5.2} & \pmv{44.0}{4.5} & \pmv{96.0}{2.4} & \pmv{61.6}{5.9} & \pmv{69.0}{2.7} & \pmv{58.0}{11.7} & \pmv{28.8}{2.3} & \pmv{93.2}{2.7} & \pmv{67.6}{6.7} & \pmv{61.9}{3.6} & 134.8 \\
        Fast-LeWM + SC & \pmv{91.6}{3.3} & \pmv{90.0}{3.2} & \pmv{81.6}{3.0} & \pmv{75.2}{5.2} & \pmv{84.6}{2.1} & \pmv{69.6}{3.6} & \pmv{44.4}{5.0} & \pmv{94.8}{2.3} & \pmv{62.8}{5.6} & \pmv{67.9}{2.4} & \pmv{49.2}{11.7} & \pmv{28.0}{3.5} & \pmv{92.8}{3.9} & \pmv{70.8}{5.6} & \pmv{60.2}{4.1} & 383.0 \\
        Sub-JEPA & \pmv{92.8}{1.8} & \pmvu{94.0}{2.4} & \pmv{86.0}{3.2} & \pmv{76.8}{3.0} & \pmv{87.4}{1.1} & \pmv{62.4}{5.0} & \pmv{48.8}{4.8} & \pmv{93.6}{5.2} & \pmv{63.6}{5.2} & \pmv{67.1}{1.3} & \pmv{32.8}{5.2} & \pmv{23.6}{1.7} & \pmv{88.8}{4.4} & \pmv{72.8}{2.3} & \pmv{54.5}{2.5} & 452.7 \\
        INTACT Direct & \pmv{98.0}{1.4} & \pmv{72.4}{9.8} & \pmv{97.6}{2.6} & \pmv{92.0}{3.2} & \pmv{90.0}{2.7} & \pmv{97.6}{3.3} & \pmv{38.4}{4.3} & \pmv{98.0}{2.4} & \pmv{71.2}{5.2} & \pmv{76.3}{1.4} & \pmv{79.2}{5.8} & \pmv{19.2}{7.3} & \pmvu{98.8}{1.1} & \pmv{74.4}{6.5} & \pmv{67.9}{2.4} & 38.3 \\
        \midrule
        \multicolumn{17}{@{}l}{\emph{Offline model-free GCRL (frozen LeWM embeddings, no lookahead)}} \\
        GCBC & \pmvu{99.6}{0.9} & \pmv{78.0}{5.8} & \pmv{26.4}{6.5} & \pmv{94.4}{3.3} & \pmv{74.6}{2.1} & \pmv{98.0}{2.4} & \pmv{60.8}{2.7} & \pmv{55.6}{8.3} & \pmvu{92.4}{5.2} & \pmv{76.7}{2.7} & \pmv{97.6}{2.2} & \pmv{45.6}{3.3} & \pmv{63.2}{7.7} & \pmvu{94.0}{2.4} & \pmv{75.1}{2.7} & 2.69 \\
        GCIVL & \pmv{98.4}{0.9} & \pmv{83.6}{3.6} & \pmv{56.4}{10.1} & \pmv{98.0}{2.0} & \pmv{84.1}{2.3} & \pmv{98.4}{1.7} & \pmv{65.6}{5.0} & \pmv{74.8}{4.1} & \pmv{92.0}{2.4} & \pmv{82.7}{1.5} & \pmv{94.0}{3.2} & \pmv{42.8}{6.4} & \pmv{82.0}{2.0} & \pmv{88.8}{4.1} & \pmv{76.9}{1.0} & 2.64 \\
        GCIQL & \pmvu{99.6}{0.9} & \pmv{60.8}{3.3} & \pmv{68.0}{8.5} & \pmv{97.2}{2.3} & \pmv{81.4}{2.5} & \pmv{94.8}{2.7} & \pmv{30.0}{3.2} & \pmv{82.4}{2.6} & \pmv{76.4}{7.9} & \pmv{70.9}{2.3} & \pmv{92.4}{2.6} & \pmv{12.8}{2.7} & \pmv{83.6}{7.9} & \pmv{83.2}{4.1} & \pmv{68.0}{1.7} & 2.65 \\
        \midrule
        \multicolumn{17}{@{}l}{\emph{Prior-free latent planning optimizers (frozen LeWM)}} \\
        LeWM + CEM & \pmv{87.2}{4.4} & \pmv{86.4}{5.5} & \pmv{97.6}{1.7} & \pmv{64.0}{4.0} & \pmv{83.8}{1.9} & \pmv{61.2}{5.4} & \pmv{48.0}{6.3} & \pmv{94.0}{3.7} & \pmv{60.8}{2.3} & \pmv{66.0}{1.9} & \pmv{36.8}{6.4} & \pmv{24.0}{4.9} & \pmv{88.4}{2.6} & \pmv{64.8}{5.4} & \pmv{53.5}{1.8} & 343.7 \\
        iCEM & \pmv{93.6}{2.2} & \pmv{51.6}{5.5} & \pmv{94.0}{3.2} & \pmv{63.6}{3.0} & \pmv{75.7}{1.2} & \pmv{63.6}{4.6} & \pmv{27.6}{9.7} & \pmv{97.6}{2.2} & \pmv{57.6}{7.5} & \pmv{61.6}{1.7} & \pmv{45.6}{5.0} & \pmv{16.8}{6.7} & \pmv{97.2}{2.3} & \pmv{64.8}{7.3} & \pmv{56.1}{2.5} & 340.3 \\
        \midrule
        \multicolumn{17}{@{}l}{\emph{Learned planners and amortized controllers over frozen LeWM}} \\
        LePlanner & \pmv{97.2}{3.3} & \pmv{89.2}{4.4} & \pmvu{98.8}{1.8} & \pmv{83.6}{5.9} & \pmv{92.2}{2.4} & \pmv{94.0}{3.2} & \pmv{39.2}{6.9} & \pmv{94.0}{3.2} & \pmv{65.2}{5.0} & \pmv{73.1}{2.0} & \pmv{80.0}{3.2} & \pmv{20.8}{2.3} & \pmv{90.4}{3.6} & \pmv{80.0}{4.2} & \pmv{67.8}{2.0} & 30.2 \\
        GC-IDM* & \pmvb{100.0}{0.0} & \pmv{87.6}{2.6} & \pmv{97.2}{2.3} & \pmv{96.0}{2.8} & \pmv{95.2}{1.3} & \pmvb{100.0}{0.0} & \pmvu{75.6}{4.3} & \pmv{97.2}{2.3} & \pmv{90.8}{3.0} & \pmvu{90.9}{1.7} & \pmvu{99.2}{1.1} & \pmvu{64.0}{8.1} & \pmv{95.6}{2.6} & \pmv{84.0}{5.1} & \pmvu{85.7}{2.4} & 26.3* \\
        LeFlow & \pmv{99.2}{1.1} & \pmvu{94.0}{5.5} & \pmv{89.2}{7.0} & \pmvb{100.0}{0.0} & \pmvu{95.6}{1.6} & \pmvu{98.8}{1.8} & \pmv{58.0}{3.2} & \pmvu{98.8}{1.1} & \pmv{80.8}{6.4} & \pmv{84.1}{1.8} & \pmv{92.8}{2.7} & \pmv{33.6}{9.0} & \pmv{97.6}{0.9} & \pmv{78.4}{2.2} & \pmv{75.6}{2.2} & 22.8 \\
        \textbf{LeShell (ours)} & \pmvu{99.6}{0.9} & \pmvb{94.4}{4.6} & \pmvb{100.0}{0.0} & \pmvu{99.6}{0.9} & \pmvb{98.4}{1.1} & \pmvb{100.0}{0.0} & \pmvb{79.2}{3.9} & \pmvb{100.0}{0.0} & \pmvb{97.2}{1.1} & \pmvb{94.1}{0.9} & \pmvb{100.0}{0.0} & \pmvb{69.6}{6.5} & \pmvb{100.0}{0.0} & \pmvb{97.6}{1.7} & \pmvb{91.8}{1.7} & 7.0 \\
        \bottomrule
    \end{tabular}}
    \endgroup
\end{table*}

\subsection{Action-Proposal Beam Search}
\label{sec:beam}

\paragraph{Offline conditional action proposal $\pi_\theta(\mathbf{u} \mid \mathbf{z}, \mathbf{z}_g)$.}
To direct search toward the goal even when far-field distances saturate, we learn an action proposal distribution from offline trajectories, conditioning directly on the current and goal embeddings.
Since multiple distinct action trajectories may reach the same goal (e.g., passing an obstacle on either side), unimodal regression tends to average across modes into invalid actions.
We therefore model the proposal as a conditional $K$-component Gaussian mixture~\citep{bishop1994mdn}:
\begin{equation}
    \pi_\theta(\mathbf{u} \mid \mathbf{z}, \mathbf{z}_g) = \sum_{k=1}^{K} w_k\,\mathcal{N}\!\bigl(\mathbf{u} \mid \boldsymbol{\mu}_k,\, \boldsymbol{\Sigma}_k\bigr),
    \label{eq:prop-gmm}
\end{equation}
where $w_k$, $\boldsymbol{\mu}_k$, and $\boldsymbol{\Sigma}_k$ are conditioned on $(\mathbf{z}, \mathbf{z}_g)$.
Because each LeWM step spans $S$ consecutive primitive environment controls, $\boldsymbol{\Sigma}_k$ models correlations across these $S$ sub-actions rather than assuming diagonal independence.
Using offline trajectory pairs $(t, g) \sim \mathcal{D}$ with $\mathbf{z}_g$ as the goal and $\mathbf{u}_t$ as the target action, we optimize $\pi_\theta$ by minimizing the dimension-normalized negative log-likelihood:
\begin{equation}
    \mathcal{L}_{\text{prop}}(\theta) = -\frac{1}{d_u}\,\mathbb{E}_{(t, g) \sim \mathcal{D}}\bigl[\log \pi_\theta(\mathbf{u}_t \mid \mathbf{z}_t, \mathbf{z}_g)\bigr].
    \label{eq:prop-loss}
\end{equation}

\paragraph{Fixed-budget grouped beam search.}
Starting from $\mathbf{z}_0$, we expand each active latent $\hat{\mathbf{z}}$ by generating $K$ candidate actions with $\pi_\theta(\cdot \mid \hat{\mathbf{z}}, \mathbf{z}_g)$ and predicting their successors with frozen $P_\psi$ (Algorithm~\ref{alg:leshell} in Appendix~\ref{app:impl}).
At $h=1$, we use $V_\phi$ (Section~\ref{sec:guidance}) to estimate the remaining steps for all $K$ successors.
The $B$ successors with the lowest estimates each start a separate group.
At depths $h=2,\dots,H-1$, we pool trajectory extensions within each group and independently retain the $m$ candidates with the fewest estimated remaining steps.
This grouped pruning strategy prevents premature concentration on a single initial action, preserving distinct first-action choices until the terminal depth.
The number of nodes expanded at each depth follows a fixed schedule ($1 \to B \to mB \to \dots \to mB$), giving exactly $N_{\text{calls}} = K(1 + B + (H - 2)mB)$ predictor calls per round.
This fixed expansion schedule yields static tensor shapes with branch-free execution (implementation details in Appendix~\ref{app:impl}).

\subsection{Progress-Aware Guidance}
\label{sec:guidance}

\paragraph{Offline remaining-step estimator $V_\phi$.}
For each hindsight state--goal pair $(t,g)$ with $g>t$, let $\Delta t(t,g)$ denote the number of environment steps from $t$ to the goal along the recorded trajectory.
We train a lightweight regressor $V_\phi$ to predict this step count by minimizing the regression loss $\ell$
\begin{equation}
    \mathcal{L}_{V}(\phi) = \mathbb{E}_{(t, g) \sim \mathcal{D}} \Bigl[\ell\bigl(V_\phi(\mathbf{z}_t, \mathbf{z}_g),\, \Delta t(t, g)\bigr)\Bigr].
    \label{eq:val-loss}
\end{equation}

\paragraph{Progress-aware guidance rule.}
On the far-field plateau, predicted successors at nearly equal $\ell_2$ distances from the goal can still differ in their estimated remaining steps.
We therefore favor candidates with lower $V_\phi(\hat{\mathbf{z}}_{h,j}, \mathbf{z}_g)$ both when forming the root groups and when pruning within them.
At $h=H$, let $d_j = \|\hat{\mathbf{z}}_{H,j} - \mathbf{z}_g\|_2$ denote the terminal distance of trajectory $j$.
Using the parameter-free terminal switching threshold $\sqrt{d_z}$ from Section~\ref{sec:shell-geom}, we select one trajectory $j^\star$ across all groups via
\begin{equation}
    j^\star = \begin{cases}
        \arg\min_{j} V_\phi(\hat{\mathbf{z}}_{H,j}, \mathbf{z}_g), & \text{if } \min_{i} d_i \ge \sqrt{d_z}, \\
        \arg\min_{j} d_j, & \text{otherwise.}
    \end{cases}
    \label{eq:shell-gate}
\end{equation}
This rule is evaluated independently in each replanning round and also applies directly to sampling optimizers (Section~\ref{sec:exp-ablation}).

\section{Experiments}
\label{sec:experiments}

\subsection{Experimental Setup}
\label{sec:exp-setup}

We evaluate LeShell on the official frozen LeWM checkpoints~\citep{maes2026lewm} for TwoRoom, Push-T, Reacher, and OGBench-Cube. We compare against a random policy, modified world models, and methods using frozen LeWM embeddings, including model-free policies trained via offline goal-conditioned reinforcement learning (GCRL), prior-free optimizers, learned planners, and amortized controllers.
Beyond the standard 25-step goal offset, we extend offsets to 50 and 75 environment steps without retraining while keeping LeShell's 25-step horizon and validation-selected fixed 116-call budget ($K = 4$, $B = 4$, $m = 2$; Appendix~\ref{app:ablation-detail}) unchanged.
We evaluate all methods on the same held-out episodes across five seeds at each offset. We measure mean decision time per 25-step window at the standard offset on the same GPU model (see Appendices~\ref{app:impl} and~\ref{app:evaluation} for implementation and hardware details).

\begin{figure*}[t]
    \centering
    \includegraphics[width=\textwidth]{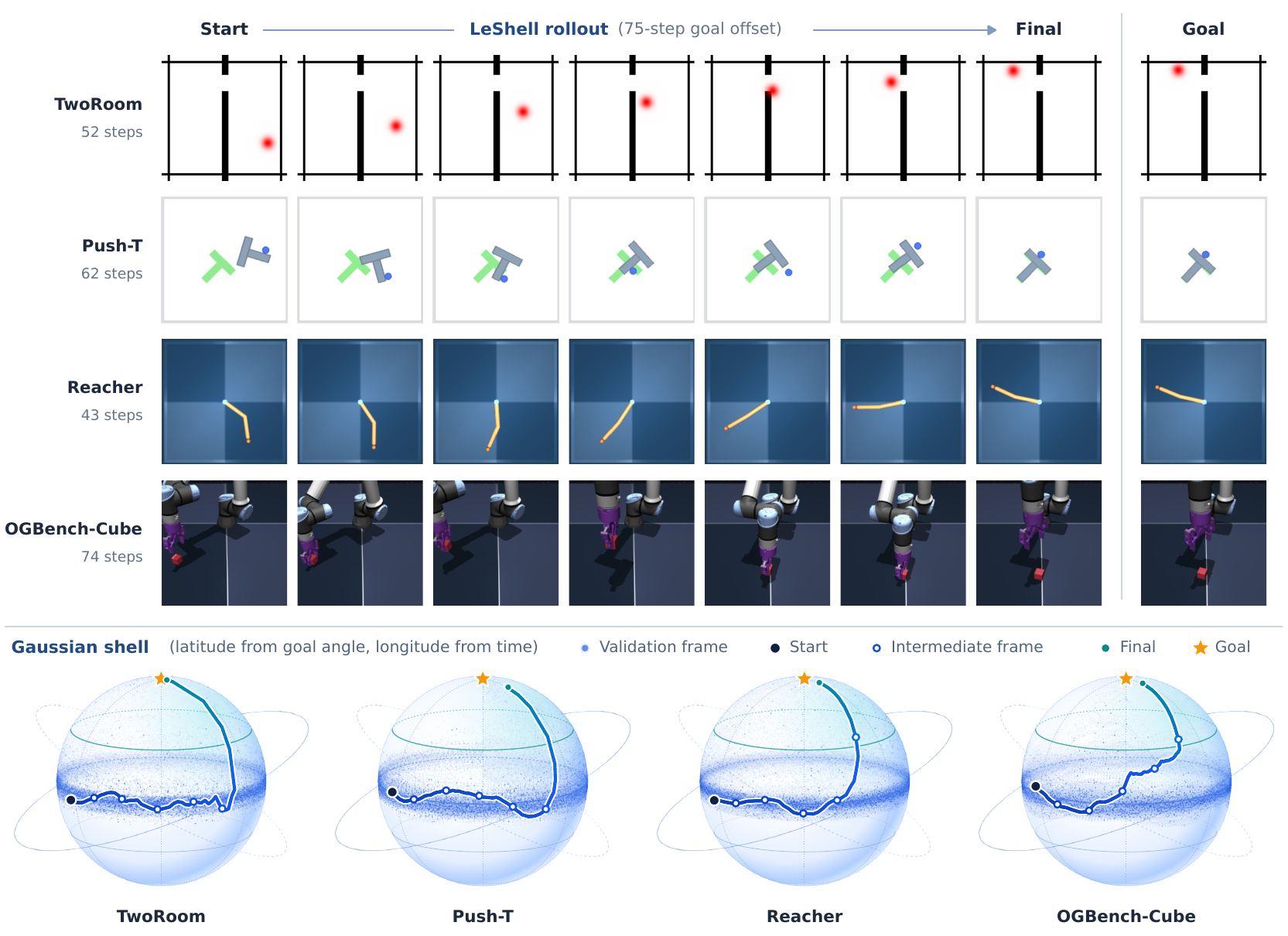}
    \caption{Closed-loop trajectories of LeShell at the 75-step goal offset. Each row shows seven evenly spaced frames from a held-out episode. Final marks the end of the segment selected to illustrate alignment with the target image (Goal). The step count gives the length of the displayed segment. The lower panels show the same trajectories on schematic Gaussian shells.}
    \label{fig:rollouts-75}
\end{figure*}

\subsection{Main Results}
\label{sec:exp-main}

LeShell achieves the highest mean closed-loop success at all three goal offsets (Table~\ref{tab:main-results}) and the lowest mean latency among world-model planners at the standard offset (Figure~\ref{fig:baseline-summary}).
With the planning horizon and per-round search budget fixed, LeShell's lead in mean success widens as the goal offset increases.
At three times the planning horizon, LeShell ranks first on all four tasks and outperforms the strongest baseline by 6.1 percentage points on average.

Figure~\ref{fig:rollouts-75} further illustrates LeShell's goal-directed behavior and terminal alignment at extended goal offsets.
In TwoRoom, the agent navigates through a narrow doorway to reach the goal in the adjacent room.
In Push-T, the agent first adjusts the orientation of the T-block, then repositions itself to correct the remaining positional error, bringing the block into close alignment with the target outline.
In OGBench-Cube, the robot performs a coordinated sequence of grasping, transporting, and placing the cube before adjusting the gripper pose.
These trajectories illustrate how LeShell coordinates intermediate actions with terminal goal alignment across successive planning rounds.

\begin{figure*}[t]
    \centering
    \includegraphics[width=\textwidth]{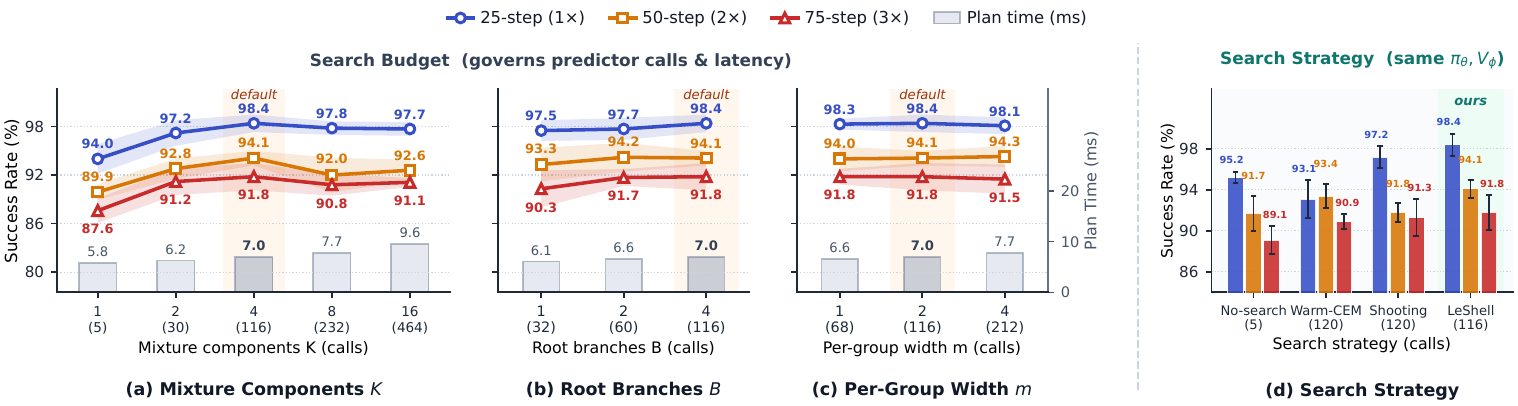}
    \caption{\textbf{Test performance under different search configurations.} \textbf{(a--c)} Sensitivity to the number of mixture components $K$, root branches $B$, and per-group width $m$. Shading marks the defaults selected on the validation set. The right axis shows mean planning latency at the 25-step offset. \textbf{(d)} Search strategies with fixed $\pi_\theta$ and $V_\phi$. Success rates are averaged across four tasks and reported as mean $\pm$ std over five seeds.}
    \label{fig:analysis}
\end{figure*}

\subsection{Execution Efficiency}
\label{sec:exp-strict}

\begin{table}[!ht]
\centering
    \caption{Strict-budget success (\%, reaching the goal within $\le 25$ / $\le 50$ / $\le 75$ steps with zero extra recovery budget) and mean environment steps across all 1,000 held-out episodes per offset ($\downarrow$, failed episodes counted at the 50 / 100 / 150 step budget). Best and second-best values per column are \textbf{bolded} and \underline{underlined}, respectively.}
    \label{tab:strict-steps}
    \scriptsize
    \setlength{\tabcolsep}{3.0pt}
    \resizebox{\columnwidth}{!}{%
    \begin{tabular}{@{}lcccccc@{}}
        \toprule
        & \multicolumn{2}{c}{25-step (1$\times$)} & \multicolumn{2}{c}{50-step (2$\times$)} & \multicolumn{2}{c}{75-step (3$\times$)} \\
        \cmidrule(lr){2-3} \cmidrule(lr){4-5} \cmidrule(lr){6-7}
        Method & $\le 25$ $\uparrow$ & Steps $\downarrow$ & $\le 50$ $\uparrow$ & Steps $\downarrow$ & $\le 75$ $\uparrow$ & Steps $\downarrow$ \\
        \midrule
        Random & 19.5 & 40.8 & 12.3 & 88.0 & 11.9 & 132.4 \\
        \midrule
        Fast-LeWM & 72.6 & 24.1 & 63.1 & 49.2 & 57.3 & 77.6 \\
        Fast-LeWM + SC & 74.6 & 24.0 & 61.5 & 50.1 & 56.8 & 78.5 \\
        Sub-JEPA & 75.7 & 23.2 & 61.6 & 50.0 & 52.5 & 84.1 \\
        INTACT Direct & 65.5 & 19.6 & 70.3 & 42.4 & 65.4 & 68.5 \\
        \midrule
        GCBC & 63.0 & 26.6 & 61.1 & 53.3 & 60.3 & 78.4 \\
        GCIVL & 70.1 & 23.9 & 68.4 & 48.0 & 65.3 & 73.2 \\
        GCIQL & 66.9 & 24.6 & 64.1 & 49.9 & 64.2 & 71.8 \\
        \midrule
        LeWM + CEM & 65.9 & 25.6 & 61.8 & 51.1 & 51.6 & 85.7 \\
        iCEM & 57.0 & 27.4 & 57.8 & 53.5 & 53.7 & 82.3 \\
        \midrule
        LePlanner & 80.0 & \textbf{16.1} & 71.2 & 39.8 & 66.1 & 62.6 \\
        GC-IDM* & 25.2 & 33.6 & 17.9 & 74.6 & 23.8 & 105.3 \\
        LeFlow & \underline{83.6} & 20.5 & \underline{77.3} & \underline{37.4} & \underline{73.5} & \underline{60.4} \\
        \textbf{LeShell (ours)} & \textbf{85.1} & \underline{16.7} & \textbf{92.5} & \textbf{29.1} & \textbf{89.6} & \textbf{41.6} \\
        \bottomrule
    \end{tabular}}
\end{table}

The standard evaluation allows up to twice the nominal goal offset in environment steps.
When success requires reaching the goal within the nominal step budget, LeShell still leads at all three offsets (Tables~\ref{tab:main-results} and~\ref{tab:strict-steps}).
At both extended offsets, LeShell completes over $97\%$ of its successful episodes within the nominal budget and uses the fewest steps on average across all episodes.
The three offline GCRL policies predict actions directly from frozen embeddings and take less time per decision than LeShell.
At the 75-step offset, LeShell achieves higher success than all three while using $42\%$--$47\%$ fewer environment steps on average.
Restricting the comparison to episodes in which both LeShell and LeWM + CEM succeed, we find that LeShell reduces mean execution length by $19\%$--$26\%$, depending on the offset.
These results indicate that LeShell improves plan quality by reaching goals in fewer environment steps while maintaining high closed-loop success.

\subsection{Ablation Study}
\label{sec:exp-ablation}

\begin{table}[htbp]
    \centering
    \caption{Ablation of Action-Proposal Beam Search ($\pi_\theta$) and Progress-Aware Guidance ($V_\phi$ with the $\sqrt{d_z}$ terminal $\ell_2$ rule), reporting 4-task aggregate closed-loop success (5-seed mean $\pm$ std \%; full per-task breakdown in Appendix~\ref{app:ablation-detail}). Rows without $V_\phi$ score candidates with ambient $\ell_2$.}
    \label{tab:ablation-2x2}
    \scriptsize
    \setlength{\tabcolsep}{2.8pt}
    \resizebox{\columnwidth}{!}{%
    \begin{tabular}{@{}lcccccc@{}}
        \toprule
        & Action-Proposal & \multicolumn{2}{c}{Progress-Aware} & \multicolumn{3}{c}{4-Task Avg.\ (\%)} \\
        \cmidrule(lr){3-4} \cmidrule(lr){5-7}
        Setting & Beam ($\pi_\theta$) & $V_\phi$ & $\sqrt{d_z}\;\ell_2$ & 25-step & 50-step & 75-step \\
        \midrule
        LeWM + CEM (baseline) & -- & -- & -- & 83.8$\pm$1.9 & 66.0$\pm$1.9 & 53.5$\pm$1.8 \\
        \midrule
        CEM + $V_\phi$ & -- & \checkmark & -- & 81.8$\pm$1.2 & 74.0$\pm$2.0 & 69.6$\pm$2.9 \\
        CEM + Progress-Aware & -- & \checkmark & \checkmark & 88.4$\pm$2.1 & 79.8$\pm$0.6 & 74.5$\pm$2.1 \\
        Action-Proposal Beam & \checkmark & -- & -- & 98.1$\pm$0.7 & 93.5$\pm$1.5 & 89.2$\pm$1.4 \\
        LeShell (w/o $\sqrt{d_z}\;\ell_2$) & \checkmark & \checkmark & -- & 97.6$\pm$1.1 & 93.3$\pm$1.4 & 91.2$\pm$0.8 \\
        \textbf{LeShell (ours)} & \checkmark & \checkmark & \checkmark & \textbf{98.4$\pm$1.1} & \textbf{94.1$\pm$0.9} & \textbf{91.8$\pm$1.7} \\
        \bottomrule
    \end{tabular}}
\end{table}

Table~\ref{tab:ablation-2x2} shows that both Action-Proposal Beam Search and Progress-Aware Guidance help planners overcome the far-field distance plateau.
The former directs trajectory expansion through goal-conditioned action proposals, achieving high success at extended goal offsets even with $\ell_2$ scoring throughout.
The latter exploits temporal progress retained in frozen embeddings to distinguish candidate trajectories with similar ambient distances but different progress toward the goal.
At the 75-step goal offset, introducing these components individually improves success over LeWM + CEM by 35.7 and 21.0 percentage points, respectively.
Episode-level comparisons further reveal that Action-Proposal Beam Search with $\ell_2$ scoring throughout also solves $93.8\%$ of the 226 episodes that CEM solves only after introducing Progress-Aware Guidance.

Combining both components yields the best planning performance at every goal offset.
With the action proposal and search budget fixed, the benefit of Progress-Aware Guidance becomes increasingly pronounced as the goal offset grows.
Although $V_\phi$ effectively guides far-field planning, using it throughout underperforms ambient $\ell_2$ at the shortest offset.
This finding is consistent with our geometric analysis.
As candidate trajectories approach the goal, ambient $\ell_2$ regains its discriminative power, enabling fine-grained terminal alignment.
The $\sqrt{d_z}$-based terminal switching rule combines the strengths of both scores, outperforming either score alone in both CEM and Action-Proposal Beam Search.

\subsection{Hyperparameter Sensitivity and Search Strategies}
\label{sec:exp-analysis}

We selected a single default configuration $(K,B,m)=(4,4,2)$ for all four tasks on the validation set (Appendix~\ref{app:ablation-detail}).
The test results in Figure~\ref{fig:analysis}a--c show that LeShell's closed-loop success is relatively insensitive to the search hyperparameters.
Across the eight configurations with $K\geq 2$, the number of predictor calls per round ranges from 30 to 464, yet mean success across the four tasks stays within 2.1 percentage points of the default at every goal offset.
With $K=1$, each step offers only one candidate action, reducing beam search to a single rollout. Mean success then falls about four percentage points below the default at each offset.

Figure~\ref{fig:analysis}d examines how the search strategy affects plan quality.
Given the same action proposal model, grouped beam search achieves higher success than autoregressive MAP rollout without search at all three offsets and reduces mean execution length by about a quarter at the longest offset.
At comparable predictor-call budgets, grouped beam search also outperforms independent proposal shooting and proposal-warm-started CEM at every offset.
These results suggest that even with goal-directed action proposals, using progress estimates at intermediate states to prune trajectories at each depth further improves plan quality.

\section{Related Work}
\label{sec:related}

\paragraph{Latent and JEPA world models.}
Visual world models learn dynamics in a compact latent space~\citep{ha2018worldmodels}.
PlaNet~\citep{hafner2019planet} and the Dreamer family~\citep{hafner2020dreamer,hafner2021dreamerv2,hafner2025dreamerv3} learn representations through pixel reconstruction, while TD-MPC and TD-MPC2 use task rewards and temporal-difference value targets~\citep{hansen2022tdmpc,hansen2024tdmpc2}.
Joint-Embedding Predictive Architectures (JEPAs)~\citep{lecun2022path} predict target representations directly in embedding space~\citep{assran2023ijepa,bardes2024vjepa,assran2025vjepa2}.
To mitigate collapse, self-supervised vision models use moving-average targets~\citep{grill2020byol}, stop-gradient operations~\citep{chen2021simsiam}, or explicit regularization of feature statistics~\citep{zbontar2021barlow,bardes2022vicreg}.
DINO-WM~\citep{zhou2025dinowm} freezes a pretrained DINOv2 encoder~\citep{oquab2024dinov2}, while PLDM~\citep{sobal2025pldm} uses a VICReg-inspired objective.
LeWorldModel (LeWM)~\citep{maes2026lewm} uses SIGReg~\citep{balestriero2025lejepa} to regularize the latent distribution and stabilize end-to-end training.
Recent work improves planning through subspace Gaussian regularization (Sub-JEPA)~\citep{zhao2026subjepa}, parallel latent prediction (Fast-LeWM)~\citep{gao2026fastlewm}, and joint intent-to-action learning (INTACT)~\citep{sun2026intact}.
These approaches involve changes to the world-model architecture or training objectives.
In our experiments, the far-field distance plateau appears even when LeWM directly encodes observations from recorded trajectories, without any predictor rollouts (Figure~\ref{fig:shell}b).
LeShell addresses this limitation at the planning stage by exploiting the goal-directed information retained in frozen LeWM embeddings.

\paragraph{Planning in latent world models.}
Visual world models commonly employ sampling-based model predictive control (CEM, iCEM)~\citep{rubinstein1997cem,chua2018pets,pinneri2021icem}, repeatedly sampling and evaluating candidate action sequences~\citep{zhou2025dinowm,maes2026lewm}.
These approaches require many predictor calls, while candidate evaluation based on ambient $\ell_2$ distance is susceptible to far-field saturation.
Recent work improves planning efficiency through amortized control (LePlanner, GC-IDM)~\citep{bansal2026leplanner,nguyen2026gcidm} and generative latent trajectory planning (LeFlow)~\citep{huang2026leflow}.
Although these approaches reduce computational overhead, their performance degrades to varying degrees at extended goal offsets in our evaluation (Table~\ref{tab:main-results}).
Our three offline goal-conditioned baselines, GCBC, GCIVL, and GCIQL~\citep{park2025ogbench}, predict action sequences directly from frozen state and goal embeddings without model rollouts.
LeShell uses the same inputs to propose several actions at each search depth.
Its fixed-budget beam search groups trajectories by their first action and uses progress estimates to prune each group independently.

\section{Conclusion}
\label{sec:conclusion}

We find that although near-orthogonality on the high-dimensional Gaussian shell causes ambient $\ell_2$ and static angular distances to saturate in the far field, frozen LeWM embeddings retain information useful for goal-directed planning.
Building on this finding, \textbf{LeShell} learns goal-conditioned action proposals and temporal progress estimates from the same offline trajectories.
The proposals direct search across the far-field plateau, where progress estimates distinguish trajectories at similar distances from the goal.
Within the geometrically derived $\sqrt{d_z}$ neighborhood, LeShell uses ambient $\ell_2$ for terminal alignment. Across all four LeWM benchmarks, LeShell achieves $98.4\%$, $94.1\%$, and $91.8\%$ mean closed-loop success at goal offsets of 25, 50, and 75 steps with 116 predictor calls per round. Compared with LeWM + CEM, it improves success by up to 38.3 percentage points and achieves a $49.3\times$ planning speedup ($7.0$\,ms per round).
LeShell's lead over the strongest baseline widens as the goal offset grows. At both extended offsets, it also uses the fewest environment steps on average.

\paragraph{Limitations.}
Like existing latent planners over frozen LeWM, LeShell plans with a fixed horizon ($H = 5$, $25$ primitive actions per round).
While a fixed rollout horizon enables static tensor shapes and deterministic low-latency execution, it cannot adapt the lookahead depth to tasks that require either finer short-range corrections or substantially longer-range coordination; extending LeShell with adaptive planning horizons or hierarchical subgoal selection is a promising direction for future work.

% TODO(ICML submission): uncomment mandatory Impact Statement before ICML submission.
% \section*{Impact Statement}
% This paper presents work whose goal is to advance the field of machine learning and visual model-based planning by improving the efficiency and reliability of latent-space planning over frozen world models.
% There are many potential societal consequences of general-purpose control and robotics research, none of which we feel must be specifically highlighted here beyond standard safety considerations when deploying learned controllers in physical environments.

\newpage

\bibliography{example_paper}

@article{lecun2022path,
  title   = {A Path Towards Autonomous Machine Intelligence},
  author  = {LeCun, Yann},
  journal = {OpenReview Preprint},
  year    = {2022},
  url     = {https://openreview.net/forum?id=BZ5a1r-kVsf}
}

@inproceedings{zhou2025dinowm,
  title     = {{DINO-WM}: World Models on Pre-trained Visual Features Enable Zero-Shot Planning},
  author    = {Zhou, Gaoyue and Pan, Hengkai and LeCun, Yann and Pinto, Lerrel},
  booktitle = {Proceedings of the 42nd International Conference on Machine Learning (ICML)},
  series    = {Proceedings of Machine Learning Research},
  volume    = {267},
  year      = {2025},
  eprint    = {2411.04983},
  archivePrefix = {arXiv}
}

@article{sobal2025pldm,
  title   = {Learning from Reward-Free Offline Data: A Case for Planning with Latent Dynamics Models},
  author  = {Sobal, Vlad and Zhang, Wancong and Cho, Kyunghyun and Balestriero, Randall and Rudner, Tim G. J. and LeCun, Yann},
  journal = {arXiv preprint arXiv:2502.14819},
  year    = {2025}
}

@article{balestriero2025lejepa,
  title   = {{LeJEPA}: Provable and Scalable Self-Supervised Learning Without the Heuristics},
  author  = {Balestriero, Randall and LeCun, Yann},
  journal = {arXiv preprint arXiv:2511.08544},
  year    = {2025}
}

@article{maes2026lewm,
  title   = {{LeWorldModel}: Stable End-to-End Joint-Embedding Predictive Architecture from Pixels},
  author  = {Maes, Lucas and Le Lidec, Quentin and Scieur, Damien and LeCun, Yann and Balestriero, Randall},
  journal = {arXiv preprint arXiv:2603.19312},
  year    = {2026}
}

@book{vershynin2018high,
  title     = {High-Dimensional Probability: An Introduction with Applications in Data Science},
  author    = {Vershynin, Roman},
  series    = {Cambridge Series in Statistical and Probabilistic Mathematics},
  volume    = {47},
  publisher = {Cambridge University Press},
  year      = {2018}
}

@inproceedings{andrychowicz2017her,
  title     = {Hindsight Experience Replay},
  author    = {Andrychowicz, Marcin and Wolski, Filip and Ray, Alex and Schneider, Jonas and Fong, Rachel and Welinder, Peter and McGrew, Bob and Tobin, Josh and Abbeel, Pieter and Zaremba, Wojciech},
  booktitle = {Advances in Neural Information Processing Systems (NeurIPS)},
  volume    = {30},
  year      = {2017}
}

@article{rubinstein1997cem,
  title   = {Optimization of Computer Simulation Models with Rare Events},
  author  = {Rubinstein, Reuven Y.},
  journal = {European Journal of Operational Research},
  volume  = {99},
  number  = {1},
  pages   = {89--112},
  year    = {1997}
}

@inproceedings{pinneri2021icem,
  title     = {Sample-Efficient Cross-Entropy Method for Real-Time Planning},
  author    = {Pinneri, Cristina and Sawant, Shambhuraj and Blaes, Sebastian and Achterhold, Jan and St{\"u}ckler, J{\"o}rg and Rol{\'i}nek, Michal and Martius, Georg},
  booktitle = {Conference on Robot Learning (CoRL)},
  series    = {Proceedings of Machine Learning Research},
  volume    = {155},
  year      = {2021}
}

@inproceedings{chi2023diffusion,
  title     = {Diffusion Policy: Visuomotor Policy Learning via Action Diffusion},
  author    = {Chi, Cheng and Feng, Siyuan and Du, Yilun and Xu, Zhenjia and Cousineau, Eric and Burchfiel, Benjamin and Song, Shuran},
  booktitle = {Robotics: Science and Systems (RSS)},
  year      = {2023}
}

@article{tassa2018dmcontrol,
  title   = {{DeepMind} Control Suite},
  author  = {Tassa, Yuval and Doron, Yotam and Muldal, Alistair and Erez, Tom and Li, Yazhe and de Las Casas, Diego and Budden, David and Abdolmaleki, Abbas and Merel, Josh and Lefrancq, Andrew and Lillicrap, Timothy and Riedmiller, Martin},
  journal = {arXiv preprint arXiv:1801.00690},
  year    = {2018}
}

@inproceedings{park2025ogbench,
  title     = {{OGBench}: Benchmarking Offline Goal-Conditioned {RL}},
  author    = {Park, Seohong and Frans, Kevin and Eysenbach, Benjamin and Levine, Sergey},
  booktitle = {International Conference on Learning Representations (ICLR)},
  year      = {2025}
}

@article{huang2026leflow,
  title   = {{LeFlow}: Generative Latent Flow Planning for World Models},
  author  = {Huang, Hsiang-Wei and Shangguan, Jianxu and Lu, Junbin and Hwang, Jenq-Neng},
  journal = {arXiv preprint arXiv:2608.24855},
  year    = {2026}
}

@article{bansal2026leplanner,
  title   = {{LePlanner}: An Iterative Amortized Controller for World Models},
  author  = {Bansal, Saksham and Naphade, Om and Aggarwal, Chayan and {Vrishin M}},
  journal = {arXiv preprint arXiv:2609.13845},
  year    = {2026}
}

@article{zhao2026subjepa,
  title   = {{Sub-JEPA}: Subspace Gaussian Regularization for Stable End-to-End World Models},
  author  = {Zhao, Kai and Nie, Dongliang and Lin, Yuchen and Luo, Zhehan and Gu, Yixiao and Fan, Deng-Ping and Zeng, Dan},
  journal = {arXiv preprint arXiv:2605.09241},
  year    = {2026}
}

@article{nguyen2026gcidm,
  title   = {Latent Geometry Beyond Search: Amortizing Planning in World Models},
  author  = {Nguyen, Hoang and Xu, Xiaohao and Huang, Xiaonan},
  journal = {arXiv preprint arXiv:2605.08732},
  year    = {2026}
}

@article{gao2026fastlewm,
  title   = {Fast {LeWorldModel}},
  author  = {Gao, Yuntian and Xu, Xiangyu},
  journal = {arXiv preprint arXiv:2606.26217},
  year    = {2026}
}

@article{sun2026intact,
  title   = {{INTACT}: Isomorphic Intent-to-Action Learning for Search-Free World Models},
  author  = {Sun, Junhan and Geng, Qizhao and Du, Jiawei and Xu, Haoyan and Wang, Yuchen and Liu, Mingzhe and Wang, Qiaozhi and Yang, Guangxin and Huang, Zengxiang and Luo, Haoyang and Chen, Jianjie and Zhang, Haifeng and Hong, Zhengdong and Wang, Jingjing and Zhu, Yuke and Feng, Yigui and Wang, Zhexiong and Dong, Fanrong and Zhao, Hao and Zhang, Guofeng},
  journal = {arXiv preprint arXiv:2607.26056},
  year    = {2026}
}

@article{singh2026objective,
  title   = {The Objective Is the Bottleneck: Latent World Models Encode What Their Planners Cannot Use},
  author  = {Singh, Joyjeet},
  journal = {arXiv preprint arXiv:2608.12959},
  year    = {2026}
}

@article{zhao2026dualwm,
  title   = {{LoL-WM}: A Latent-over-Latent World Model for Long-Horizon Planning},
  author  = {Zhao, Delin and Yue, Zhengrong and Zhuang, Shaobin and He, Junlin and Chen, Xiaoyu and Wang, Zikang and Liu, Yuxin and Wang, Limin and Wang, Yali},
  journal = {arXiv preprint arXiv:2609.37644},
  year    = {2026}
}

@inproceedings{kostrikov2022iql,
  title     = {Offline Reinforcement Learning with Implicit {Q}-Learning},
  author    = {Kostrikov, Ilya and Nair, Ashvin and Levine, Sergey},
  booktitle = {International Conference on Learning Representations (ICLR)},
  year      = {2022}
}

@inproceedings{loshchilov2019adamw,
  title     = {Decoupled Weight Decay Regularization},
  author    = {Loshchilov, Ilya and Hutter, Frank},
  booktitle = {International Conference on Learning Representations (ICLR)},
  year      = {2019}
}

@article{hafner2025dreamerv3,
  title   = {Mastering Diverse Control Tasks through World Models},
  author  = {Hafner, Danijar and Pasukonis, Jurgis and Ba, Jimmy and Lillicrap, Timothy},
  journal = {Nature},
  volume  = {640},
  pages   = {647--653},
  year    = {2025}
}

@inproceedings{hansen2024tdmpc2,
  title     = {{TD-MPC2}: Scalable, Robust World Models for Continuous Control},
  author    = {Hansen, Nicklas and Su, Hao and Wang, Xiaolong},
  booktitle = {International Conference on Learning Representations (ICLR)},
  year      = {2024}
}

@article{ha2018worldmodels,
  title   = {World Models},
  author  = {Ha, David and Schmidhuber, J{\"u}rgen},
  journal = {arXiv preprint arXiv:1803.10122},
  year    = {2018}
}

@inproceedings{hafner2019planet,
  title     = {Learning Latent Dynamics for Planning from Pixels},
  author    = {Hafner, Danijar and Lillicrap, Timothy and Fischer, Ian and Villegas, Ruben and Ha, David and Lee, Honglak and Davidson, James},
  booktitle = {Proceedings of the 36th International Conference on Machine Learning (ICML)},
  year      = {2019}
}

@inproceedings{hafner2020dreamer,
  title     = {Dream to Control: Learning Behaviors by Latent Imagination},
  author    = {Hafner, Danijar and Lillicrap, Timothy and Ba, Jimmy and Norouzi, Mohammad},
  booktitle = {International Conference on Learning Representations (ICLR)},
  year      = {2020}
}

@inproceedings{hansen2022tdmpc,
  title     = {Temporal Difference Learning for Model Predictive Control},
  author    = {Hansen, Nicklas and Wang, Xiaolong and Su, Hao},
  booktitle = {Proceedings of the 39th International Conference on Machine Learning (ICML)},
  year      = {2022}
}

@inproceedings{assran2023ijepa,
  title     = {Self-Supervised Learning from Images with a Joint-Embedding Predictive Architecture},
  author    = {Assran, Mahmoud and Duval, Quentin and Misra, Ishan and Bojanowski, Piotr and Vincent, Pascal and Rabbat, Michael and LeCun, Yann and Ballas, Nicolas},
  booktitle = {Proceedings of the IEEE/CVF Conference on Computer Vision and Pattern Recognition (CVPR)},
  year      = {2023}
}

@article{bardes2024vjepa,
  title   = {Revisiting Feature Prediction for Learning Visual Representations from Video},
  author  = {Bardes, Adrien and Garrido, Quentin and Ponce, Jean and Chen, Xinlei and Rabbat, Michael and LeCun, Yann and Assran, Mahmoud and Ballas, Nicolas},
  journal = {arXiv preprint arXiv:2404.08471},
  year    = {2024}
}

@article{assran2025vjepa2,
  title   = {{V-JEPA 2}: Self-Supervised Video Models Enable Understanding, Prediction and Planning},
  author  = {Assran, Mahmoud and Bardes, Adrien and Fan, David and Garrido, Quentin and Howes, Russell and Komeili, Mojtaba and Muckley, Matthew and Rizvi, Ammar and Roberts, Claire and Sinha, Koustuv and Zholus, Artem and others},
  journal = {arXiv preprint arXiv:2506.09985},
  year    = {2025}
}

@inproceedings{bardes2022vicreg,
  title     = {{VICReg}: Variance-Invariance-Covariance Regularization for Self-Supervised Learning},
  author    = {Bardes, Adrien and Ponce, Jean and LeCun, Yann},
  booktitle = {International Conference on Learning Representations (ICLR)},
  year      = {2022}
}

@inproceedings{zbontar2021barlow,
  title     = {Barlow Twins: Self-Supervised Learning via Redundancy Reduction},
  author    = {Zbontar, Jure and Jing, Li and Misra, Ishan and LeCun, Yann and Deny, St{\'e}phane},
  booktitle = {Proceedings of the 38th International Conference on Machine Learning (ICML)},
  year      = {2021}
}

@article{oquab2024dinov2,
  title   = {{DINOv2}: Learning Robust Visual Features without Supervision},
  author  = {Oquab, Maxime and Darcet, Timoth{\'e}e and Moutakanni, Th{\'e}o and Vo, Huy and Szafraniec, Marc and Khalidov, Vasil and Fernandez, Pierre and Haziza, Daniel and Massa, Francisco and El-Nouby, Alaaeldin and others},
  journal = {Transactions on Machine Learning Research (TMLR)},
  year    = {2024}
}

@inproceedings{chua2018pets,
  title     = {Deep Reinforcement Learning in a Handful of Trials using Probabilistic Dynamics Models},
  author    = {Chua, Kurtland and Calandra, Roberto and McAllister, Rowan and Levine, Sergey},
  booktitle = {Advances in Neural Information Processing Systems (NeurIPS)},
  volume    = {31},
  year      = {2018}
}

@techreport{bishop1994mdn,
  title       = {Mixture Density Networks},
  author      = {Bishop, Christopher M.},
  institution = {Aston University},
  number      = {NCRG/94/004},
  year        = {1994}
}

@inproceedings{hafner2021dreamerv2,
  title     = {Mastering {Atari} with Discrete World Models},
  author    = {Hafner, Danijar and Lillicrap, Timothy and Norouzi, Mohammad and Ba, Jimmy},
  booktitle = {International Conference on Learning Representations (ICLR)},
  year      = {2021},
  archivePrefix = {arXiv},
  eprint    = {2010.02193}
}

@inproceedings{grill2020byol,
  title     = {Bootstrap Your Own Latent -- A New Approach to Self-Supervised Learning},
  author    = {Grill, Jean-Bastien and Strub, Florian and Altch{\'e}, Florent and Tallec, Corentin and Richemond, Pierre and Buchatskaya, Elena and Doersch, Carl and Avila Pires, Bernardo and Guo, Zhaohan and Gheshlaghi Azar, Mohammad and Piot, Bilal and Kavukcuoglu, Koray and Munos, Remi and Valko, Michal},
  booktitle = {Advances in Neural Information Processing Systems (NeurIPS)},
  volume    = {33},
  year      = {2020},
  archivePrefix = {arXiv},
  eprint    = {2006.07733}
}

@inproceedings{chen2021simsiam,
  title     = {Exploring Simple Siamese Representation Learning},
  author    = {Chen, Xinlei and He, Kaiming},
  booktitle = {Proceedings of the IEEE/CVF Conference on Computer Vision and Pattern Recognition (CVPR)},
  year      = {2021},
  archivePrefix = {arXiv},
  eprint    = {2011.10566}
}

@inproceedings{todorov2012mujoco,
  title     = {{MuJoCo}: A Physics Engine for Model-Based Control},
  author    = {Todorov, Emanuel and Erez, Tom and Tassa, Yuval},
  booktitle = {IEEE/RSJ International Conference on Intelligent Robots and Systems (IROS)},
  year      = {2012},
  doi       = {10.1109/IROS.2012.6386109}
}
\bibliographystyle{icml2027}

%%%%%%%%%%%%%%%%%%%%%%%%%%%%%%%%%%%%%%%%%%%%%%%%%%%%%%%%%%%%%%%%%%%%%%%%%%%%%%%
%%%%%%%%%%%%%%%%%%%%%%%%%%%%%%%%%%%%%%%%%%%%%%%%%%%%%%%%%%%%%%%%%%%%%%%%%%%%%%%
% APPENDIX
%%%%%%%%%%%%%%%%%%%%%%%%%%%%%%%%%%%%%%%%%%%%%%%%%%%%%%%%%%%%%%%%%%%%%%%%%%%%%%%
%%%%%%%%%%%%%%%%%%%%%%%%%%%%%%%%%%%%%%%%%%%%%%%%%%%%%%%%%%%%%%%%%%%%%%%%%%%%%%%
\newpage
\appendix
\onecolumn

\section{Proof of Proposition~\ref{prop:shell}}
\label{app:shell-proof}

\begin{proof}
Let $\mathbf{z}, \mathbf{z}_g \stackrel{\mathrm{i.i.d.}}{\sim} \mathcal{N}(\mathbf{0}, \mathbf{I}_{d_z})$ with $\hat{\mathbf{z}} = \mathbf{z}/\|\mathbf{z}\|_2$, $\hat{\mathbf{z}}_g = \mathbf{z}_g/\|\mathbf{z}_g\|_2$, and $\cos\theta = \langle \hat{\mathbf{z}}, \hat{\mathbf{z}}_g \rangle$.

\paragraph{Part 1 (Thin Gaussian shell of radius $\sqrt{d_z}$).}
Since $z_i \stackrel{\mathrm{i.i.d.}}{\sim} \mathcal{N}(0, 1)$, the squared norm satisfies $\|\mathbf{z}\|_2^2 = \sum_{i=1}^{d_z} z_i^2 \sim \chi^2_{d_z}$ with $\mathbb{E}[\|\mathbf{z}\|_2^2] = d_z$, so $\|\mathbf{z}\|_2 \sim \chi_{d_z}$ by definition, with exact mean $\mathbb{E}[\|\mathbf{z}\|_2] = \sqrt{2}\,g(d_z/2)$ where $g(x) = \Gamma(x + \tfrac{1}{2})/\Gamma(x)$.
Define $a(x) = g(x)^2 / (x - \tfrac{1}{4})$ for $x > \tfrac{1}{4}$.
Using $\Gamma(y + 1) = y\,\Gamma(y)$ gives $g(x + 1) = \tfrac{x + 1/2}{x}\,g(x)$, and hence
\[
    \frac{a(x + 1)}{a(x)}
    = \frac{(x + \tfrac{1}{2})^2 (x - \tfrac{1}{4})}{x^2 (x + \tfrac{3}{4})}
    = \frac{x^3 + \tfrac{3}{4}x^2 - \tfrac{1}{16}}{x^3 + \tfrac{3}{4}x^2}
    < 1.
\]
Thus $a(x + n)$ decreases strictly with $n \in \mathbb{N}$.
Since Stirling's formula implies $\lim_{y \to \infty} g(y)^2 / y = 1$, we have $\lim_{n \to \infty} a(x + n) = 1$, and therefore $a(x) > 1$ for every $x > \tfrac{1}{4}$.
Evaluating at $x = d_z/2 \ge \tfrac{1}{2}$ yields $(\mathbb{E}[\|\mathbf{z}\|_2])^2 = 2\,g(d_z/2)^2 > d_z - \tfrac{1}{2}$.
Combined with Jensen's inequality $\mathbb{E}[\|\mathbf{z}\|_2] < \sqrt{\mathbb{E}[\|\mathbf{z}\|_2^2]} = \sqrt{d_z}$, we obtain $\sqrt{d_z - \tfrac{1}{2}} < \mathbb{E}[\|\mathbf{z}\|_2] < \sqrt{d_z}$ and
\[
    \begin{aligned}
        \operatorname{Var}(\|\mathbf{z}\|_2)
        &= \mathbb{E}[\|\mathbf{z}\|_2^2] - (\mathbb{E}[\|\mathbf{z}\|_2])^2 \\
        &< d_z - \left(d_z - \frac{1}{2}\right)
        = \frac{1}{2},
    \end{aligned}
\]
so $\operatorname{Std}(\|\mathbf{z}\|_2) < 1/\sqrt{2}$ for every $d_z \ge 1$ (with $\operatorname{Std}(\|\mathbf{z}\|_2) \to 1/\sqrt{2}$ as $d_z \to \infty$; cf.~\citealp{vershynin2018high}, Theorem~3.1.1).

\paragraph{Part 2 (Orthogonal far-field plateau at $\sqrt{2d_z}$).}
Condition on $\hat{\mathbf{z}}_g$ and rotate coordinates so that $\hat{\mathbf{z}}_g = (1, 0, \dots, 0)^\top$.
By rotational invariance of $\mathcal{N}(\mathbf{0}, \mathbf{I}_{d_z})$, $\mathbf{z} = (z_1, \dots, z_{d_z})^\top \sim \mathcal{N}(\mathbf{0}, \mathbf{I}_{d_z})$ in the rotated frame, and
\[
    \cos\theta = \langle \hat{\mathbf{z}}, \hat{\mathbf{z}}_g \rangle = \hat{z}_1 = \frac{z_1}{\sqrt{z_1^2 + \sum_{i=2}^{d_z} z_i^2}}.
\]
By sign symmetry, $\mathbb{E}[\hat{z}_1] = 0$.
Since $\sum_{i=1}^{d_z} \hat{z}_i^2 = \|\hat{\mathbf{z}}\|_2^2 = 1$ almost surely and all $d_z$ coordinates have identical marginal distributions,
\[
    1 = \mathbb{E}\!\left[\sum_{i=1}^{d_z} \hat{z}_i^2\right] = d_z\,\mathbb{E}[\hat{z}_1^2]
    \implies \operatorname{Var}(\cos\theta) = \frac{1}{d_z},
\]
so $\operatorname{Std}(\cos\theta) = 1/\sqrt{d_z}$.
Directly in ambient coordinates, independence of $\mathbf{z}$ and $\mathbf{z}_g$ implies $\mathbf{z} - \mathbf{z}_g \sim \mathcal{N}(\mathbf{0}, 2\mathbf{I}_{d_z})$, i.e., $\frac{1}{\sqrt{2}}(\mathbf{z} - \mathbf{z}_g) \sim \mathcal{N}(\mathbf{0}, \mathbf{I}_{d_z})$.
Hence $\|\mathbf{z} - \mathbf{z}_g\|_2 \sim \sqrt{2}\,\chi_{d_z}$, and Part~1 immediately gives $\sqrt{2d_z - 1} < \mathbb{E}[\|\mathbf{z} - \mathbf{z}_g\|_2] < \sqrt{2d_z}$ and $\operatorname{Std}(\|\mathbf{z} - \mathbf{z}_g\|_2) < 1$.

\paragraph{Part 3 (Near-goal cap boundary at $\sqrt{d_z}$).}
For any $\mathbf{x}, \mathbf{y} \in \mathbb{R}^{d_z}$ with $\|\mathbf{x}\|_2 = \|\mathbf{y}\|_2 = \sqrt{d_z}$, the law of cosines gives
\[
    \begin{aligned}
        \|\mathbf{x} - \mathbf{y}\|_2
        &= \sqrt{\|\mathbf{x}\|_2^2 + \|\mathbf{y}\|_2^2 - 2\|\mathbf{x}\|_2\|\mathbf{y}\|_2 \cos\theta} \\
        &= \sqrt{2d_z (1 - \cos\theta)},
    \end{aligned}
\]
so $\|\mathbf{x} - \mathbf{y}\|_2 < \sqrt{d_z} \iff 2d_z(1 - \cos\theta) < d_z \iff \cos\theta > \tfrac{1}{2}$ (equivalently $\theta < \pi/3$, and $\|\mathbf{x} - \mathbf{y}\|_2 < \|\mathbf{x}\|_2$).
For $\mathbf{z}, \mathbf{z}_g \stackrel{\mathrm{i.i.d.}}{\sim} \mathcal{N}(\mathbf{0}, \mathbf{I}_{d_z})$, squaring $|\cos\theta| > \tfrac{1}{2}$ in the rotated frame of Part~2 gives the equivalent event
\[
    \begin{aligned}
        |\cos\theta| > \frac{1}{2}
        &\iff \frac{z_1^2}{z_1^2 + \sum_{i=2}^{d_z} z_i^2} > \frac{1}{4} \\
        &\iff 3 z_1^2 - \sum_{i=2}^{d_z} z_i^2 > 0.
    \end{aligned}
\]
Setting $Y = \exp\!\bigl(\tfrac{1}{8}(3 z_1^2 - \sum_{i=2}^{d_z} z_i^2)\bigr)$, applying Markov's inequality, and using independence together with the standard Gaussian square MGF $\mathbb{E}[e^{a z^2}] = (1 - 2a)^{-1/2}$ ($a < \tfrac{1}{2}$) gives
\[
    \begin{aligned}
        \mathbb{P}\!\left(|\cos\theta| > \tfrac{1}{2}\right)
        &= \mathbb{P}(Y > 1) \le \mathbb{E}[Y] \\
        &= \left(1 - \tfrac{3}{4}\right)^{-\frac{1}{2}} \left(1 + \tfrac{1}{4}\right)^{-\frac{d_z - 1}{2}} \\
        &= 2\left(\tfrac{4}{5}\right)^{\frac{d_z - 1}{2}}.
    \end{aligned}
\]
By sign symmetry of $z_1$, $\mathbb{P}(\cos\theta > \tfrac{1}{2}) = \tfrac{1}{2}\mathbb{P}(|\cos\theta| > \tfrac{1}{2}) \le (4/5)^{(d_z - 1)/2}$, which evaluates to $\approx 5.56 \times 10^{-10}$ at $d_z = 192$.
\end{proof}

\section{Architecture and Implementation Details}
\label{app:impl}

All four benchmarks (TwoRoom, Push-T, Reacher, and OGBench-Cube) share the same architectural, normalization, and optimization settings.

\paragraph{Dataset split and planning context $\mathbf{c}_t$.}
Each offline dataset is partitioned at the episode level into disjoint $72\% / 8\% / 20\%$ training, validation, and held-out evaluation splits (zero episode overlap).
We use only the training split to compute the per-dimension latent mean $\boldsymbol{\mu}_z$ and standard deviation $\boldsymbol{\sigma}_z$ (clamped $\ge 0.02$), plus primitive action mean $\boldsymbol{\mu}_a$ and standard deviation $\boldsymbol{\sigma}_a$ (clamped $\ge 10^{-6}$).
Matching frozen LeWM's $W = 3$ sliding context window and transition stride $S = 5$ ($d_z = 192$, $d_u = S d_a$), the shared planning context $\mathbf{c}_t \in \mathbb{R}^{4 d_z + 2 d_u + 2}$ concatenates:
(i)~the normalized current latent $(\mathbf{z}_t - \boldsymbol{\mu}_z) \oslash \boldsymbol{\sigma}_z$,
(ii)~the normalized relative goal offset $(\mathbf{z}_g - \mathbf{z}_t) \oslash \boldsymbol{\sigma}_z$,
(iii)~the $W - 1 = 2$ normalized relative history differences $(\mathbf{z}_{t-2} - \mathbf{z}_t) \oslash \boldsymbol{\sigma}_z$ and $(\mathbf{z}_{t-1} - \mathbf{z}_t) \oslash \boldsymbol{\sigma}_z$,
(iv)~the $W - 1 = 2$ normalized previous actions (zero-filled when unavailable), and
(v)~the $W - 1 = 2$ binary validity indicators in $\{0, 1\}$.

\paragraph{Action proposal $\pi_\theta$ architecture and intra-step coupling.}
We parameterize $\pi_\theta(\mathbf{u} \mid \mathbf{c})$ with a lightweight 3-layer pre-norm Transformer encoder (hidden width $192$, $6$ attention heads, FFN width $384$, GELU, zero dropout).
The input sequence consists of $4$ context tokens (the two history steps, current state, and goal offset, each linearly projected from $d_z + d_u + 1$ dimensions) followed by $S = 5$ learnable sub-step query tokens with learned positional embeddings; an attention mask prevents context tokens from attending to query tokens, and unavailable history slots are key-padding masked.
Mean-pooled query outputs predict the $K = 4$ mixture logits and strictly lower-triangular coupling coefficients $\boldsymbol{\alpha}_{k,s,j} = 1.5\tanh(\cdot)$ ($1 \le j < s \le S$, zero-initialized so training starts from diagonal covariance), while per-query outputs predict sub-step means $\boldsymbol{\mu}_{k,s}$ and log-scales $\log \boldsymbol{\sigma}_{k,s} \in [-3.0, 0.7]$.

For component $k$, writing the sub-step residual as $\mathbf{r}_{k,s} = \mathbf{a}_s - \boldsymbol{\mu}_{k,s}$, we apply the unit lower-triangular whitening transform $L_k$ across sub-steps:
\begin{equation}
    \begin{aligned}
        \tilde{\mathbf{r}}_{k,s} &= \mathbf{r}_{k,s} - \sum_{j=1}^{s-1} \boldsymbol{\alpha}_{k,s,j} \odot \mathbf{r}_{k,j}, \\
        -\log p_k(\mathbf{u} \mid \mathbf{c}) &= \sum_{s=1}^{S} \mathbf{1}^\top \!\Bigl(\tfrac{1}{2}(\tilde{\mathbf{r}}_{k,s} \oslash \boldsymbol{\sigma}_{k,s})^{\odot 2} \\
        &\qquad\qquad + \log \boldsymbol{\sigma}_{k,s} + \tfrac{1}{2}\log 2\pi\Bigr).
    \end{aligned}
    \label{eq:app-temporal-nll}
\end{equation}
Because $\det L_k = 1$, Eq.~\eqref{eq:app-temporal-nll} is exact, and sampling inverts $L_k$ in closed form via $S$-step forward substitution from $\boldsymbol{\epsilon} \sim \mathcal{N}(\mathbf{0}, \mathbf{I}_{d_u})$, followed by clipping raw actions to $[-1, 1]$.

\paragraph{Proposal training objective.}
We minimize the dimension-normalized mixture negative log-likelihood $\mathcal{L}_{\text{prop}}(\theta) = -\frac{1}{d_u}\,\mathbb{E}_{(\mathbf{c}_t,\mathbf{u}_t)\sim\mathcal{D}}[\log \sum_{k=1}^{K} w_k(\mathbf{c}_t)\,p_k(\mathbf{u}_t \mid \mathbf{c}_t)]$ directly over offline trajectory pairs.

\paragraph{Remaining-step estimator $V_\phi$.}
We parameterize $V_\phi$ with a two-block residual MLP (width $384$, LayerNorm, SiLU) that outputs a scalar $f_\phi(\mathbf{c}_t)$.
We train the network to predict $\log(1+\Delta t(t,g))$ by minimizing the mean squared error
\begin{equation}
    \mathcal{L}_V(\phi) = \mathbb{E}_{(t,g)\sim\mathcal{D}}\!\left[\left(f_\phi(\mathbf{c}_t) - \log(1+\Delta t(t,g))\right)^2\right].
    \label{eq:app-value-loss}
\end{equation}
At inference time, we recover the estimated remaining step count as $V_\phi(\mathbf{c}) = \exp(\operatorname{clip}(f_\phi(\mathbf{c}), 0, 5)) - 1$.

\paragraph{Optimization, planning budget, and execution.}
Hindsight training pairs $(t, g)$ are sampled online from training trajectories with $65\%$ short offsets ($\le 6$ predictor steps) and $35\%$ full-episode offsets.
We train each head with its own fused AdamW optimizer~\citep{loshchilov2019adamw}. Training uses an initial learning rate of $5\times 10^{-4}$, cosine decay to $3\times 10^{-5}$ over $12{,}500$ updates, a batch size of $1{,}024$, \texttt{bfloat16} mixed precision, and gradient norm clipping at $2.0$.
We select the checkpoint with the lowest validation loss for each module independently using $8{,}192$ fixed validation pairs per task.

At inference time, we use $H = 5$, $S = 5$ ($25$ primitive actions per planning round), and the shared budget $K = 4$, $B = 4$, $m = 2$ (Appendix~\ref{app:ablation-detail}), yielding exactly $N_{\text{calls}} = 4(1 + 4 + 3 \cdot 2 \cdot 4) = 116$ frozen predictor calls per round and shell threshold $\sqrt{d_z} = \sqrt{192} \approx 13.86$.
When drawing $K$ candidate actions from $\pi_\theta$ at each node, we use unique-mean sampling---taking the noise-free component mean $\boldsymbol{\mu}_k$ on the first occurrence of each sampled component and adding Gaussian perturbations only on repeated draws---to balance mode precision and exploration.
Because the fixed-budget search operates on static tensor shapes with branch-free control flow, it naturally supports static CUDA Graph acceleration; we capture two fixed-shape graphs corresponding to root history sizes $1$ (first planning round) and $W = 3$ (subsequent closed-loop rounds) with registered deterministic RNG state.
Table~\ref{tab:hyperparams} summarizes all shared hyperparameters, and Algorithm~\ref{alg:leshell} details the complete single-round planning procedure.

\begin{table*}[t]
    \centering
    \caption{\textbf{Shared LeShell hyperparameters across all four benchmarks.}}
    \label{tab:hyperparams}
    \small
    \begin{tabular}{@{}ll@{}}
        \toprule
        \textbf{Component / Parameter} & \textbf{Value} \\
        \midrule
        Frozen LeWM latent dim $d_z$, window $W$, stride $S$ & $192$, $3$, $5$ \\
        Planning horizon $H$ & $5$ ($25$ primitive steps) \\
        Mixture components $K$, root branches $B$, per-group width $m$ & $4$, $4$, $2$ \\
        Fixed predictor calls per round $N_{\text{calls}}$ & $116$ \\
        Terminal shell switching radius $\sqrt{d_z}$ & $\sqrt{192} \approx 13.86$ \\
        Proposal $\pi_\theta$ Transformer (layers / width / heads / FFN) & $3$ / $192$ / $6$ / $384$ \\
        Progress estimator $V_\phi$ Residual MLP (blocks / width) & $2$ / $384$ \\
        Optimizer (AdamW), LR schedule, updates, batch size & $5\times 10^{-4} \to 3\times 10^{-5}$ cosine, $12{,}500$, $1{,}024$ \\
        Episode split (train / validation / held-out eval) & $72\%$ / $8\%$ / $20\%$ \\
        \bottomrule
    \end{tabular}
\end{table*}

\begin{algorithm}[t]
    \caption{LeShell Single-Round Latent Planning}
    \label{alg:leshell}
    \begin{algorithmic}[1]
        \STATE {\bfseries Input:} Current latent $\mathbf{z}_0$, goal $\mathbf{z}_g$, frozen predictor $P_\psi$, proposal $\pi_\theta$, progress estimator $V_\phi$, horizon $H$, candidates $K$, root branches $B$, per-group width $m$.
        \STATE {\bfseries Output:} Planned action sequence $\mathbf{u}_{0:H-1}$.
        \STATE Initialize active beam $\mathcal{B}_0 \leftarrow \{\mathbf{z}_0\}$ and action tapes $\mathcal{T}_0 \leftarrow \{\emptyset\}$.
        \FOR{$h = 1$ {\bfseries to} $H$}
            \STATE Draw $K$ proposals per latent $\hat{\mathbf{z}} \in \mathcal{B}_{h-1}$ from $\pi_\theta(\cdot \mid \hat{\mathbf{z}}, \mathbf{z}_g)$ (unique-mean sampling).
            \STATE Roll out all candidates one step via frozen $P_\psi$ to obtain $\{\hat{\mathbf{z}}_{h,j}\}$.
            \STATE Extend each candidate's parent action sequence with its proposed action.
            \STATE Compute progress scores $v_j \leftarrow V_\phi(\hat{\mathbf{z}}_{h,j}, \mathbf{z}_g)$ for all candidates.
            \IF{$h = 1$}
                \STATE Keep top-$B$ candidates with smallest $v_j$ as $\mathcal{B}_1$ (defining $B$ root groups).
            \ELSIF{$h < H$}
                \STATE Keep top-$m$ candidates with smallest $v_j$ independently within each root group to form $\mathcal{B}_h$.
            \ELSE
                \STATE Compute $d_j \leftarrow \|\hat{\mathbf{z}}_{H,j} - \mathbf{z}_g\|_2$ for all terminal leaves.
                \STATE Select $j^\star \leftarrow \arg\min_j v_j$ if $\min_i d_i \ge \sqrt{d_z}$ else $\arg\min_j d_j$ (branch-free selection).
                \STATE {\bfseries return} the complete action sequence $\mathbf{u}_{0:H-1}$ of $j^\star$.
            \ENDIF
            \STATE Retain the action sequences of the selected candidates in $\mathcal{T}_h$.
        \ENDFOR
    \end{algorithmic}
\end{algorithm}

\section{Evaluation Protocol and Baselines}
\label{app:evaluation}

\paragraph{Tasks and data.}
TwoRoom tests navigation around a wall in 2D, and Push-T~\citep{chi2023diffusion} tests contact-rich planar pushing.
Reacher~\citep{tassa2018dmcontrol} and OGBench-Cube~\citep{park2025ogbench} use MuJoCo~\citep{todorov2012mujoco} to simulate target reaching with a two-joint arm and 3D block manipulation, respectively.
Training uses only offline data, with no external rewards or online interaction.

\paragraph{Evaluation protocol.}
For each goal offset, we select a fixed set of 50 held-out episodes per task and seed (42--46).
The 25-, 50-, and 75-step offsets correspond to one, two, and three planning horizons, with episode budgets of 50, 100, and 150 environment steps, respectively.
A full planning round spans five LeWM prediction steps, each covering five primitive actions.
In addition to closed-loop success and mean decision time per 25-step window at the standard offset (measured on a single RTX 4090 GPU), we report strict-budget success (reaching the goal within the nominal goal-offset step count, i.e., $\le 25$ / $\le 50$ / $\le 75$ steps with zero extra recovery budget), mean environment steps across all episodes, and the number of predictor calls per round.

\paragraph{Baselines.}
Random samples each action coordinate independently and uniformly from $[-1,1]$ over a 25-step window, without using the current observation or the goal.
We evaluate Fast-LeWM and Fast-LeWM + SC~\citep{gao2026fastlewm}, Sub-JEPA~\citep{zhao2026subjepa}, and INTACT Direct~\citep{sun2026intact} using the authors' pretrained checkpoints.
On frozen LeWM, we compare against LeWM + CEM~\citep{maes2026lewm,rubinstein1997cem} and iCEM~\citep{pinneri2021icem}, as well as LePlanner~\citep{bansal2026leplanner}, GC-IDM*~\citep{nguyen2026gcidm}, and LeFlow~\citep{huang2026leflow} trained on the same $72\%$ episode split as LeShell.
We train GCBC, GCIVL, and GCIQL on the same split using adaptations of the OGBench implementations~\citep{park2025ogbench}.
GCIVL and GCIQL are goal-conditioned variants of implicit Q-learning~\citep{kostrikov2022iql}.
Each policy takes the frozen LeWM embeddings of the current and goal observations and outputs 25 actions in one pass without predictor rollouts.
The asterisk denotes the repository's five-step action head for GC-IDM. We report its cumulative planning time per 25-step window.

\begin{table*}[t]
    \centering
    \caption{Closed-loop success (\%) on the test set by task and goal offset. Each task column reports the mean over five seeds. The Avg.\ column reports the mean $\pm$ standard deviation of the four-task average across seeds.}
    \label{tab:app-ablation-detail}
    \scriptsize
    \setlength{\tabcolsep}{2.6pt}
    \resizebox{\textwidth}{!}{%
    \begin{tabular}{@{}lcccc@{\hspace{3pt}}c@{\hspace{5pt}}cccc@{\hspace{3pt}}c@{\hspace{5pt}}cccc@{\hspace{3pt}}c@{}}
        \toprule
        & \multicolumn{5}{c}{25-step (1$\times$)} & \multicolumn{5}{c}{50-step (2$\times$)} & \multicolumn{5}{c}{75-step (3$\times$)} \\
        \cmidrule(lr){2-6} \cmidrule(lr){7-11} \cmidrule(lr){12-16}
        Setting & TR & PT & RE & CB & Avg. & TR & PT & RE & CB & Avg. & TR & PT & RE & CB & Avg. \\
        \midrule
        \multicolumn{16}{@{}l}{\emph{Component ablations (Table~\ref{tab:ablation-2x2})}} \\
        LeWM + CEM (baseline) & 87.2 & 86.4 & 97.6 & 64.0 & 83.8$\pm$1.9 & 61.2 & 48.0 & 94.0 & 60.8 & 66.0$\pm$1.9 & 36.8 & 24.0 & 88.4 & 64.8 & 53.5$\pm$1.8 \\
        CEM + $V_\phi$ & 100.0 & 80.0 & 84.0 & 63.2 & 81.8$\pm$1.2 & 100.0 & 37.6 & 98.0 & 60.4 & 74.0$\pm$2.0 & 96.0 & 25.2 & 100.0 & 57.2 & 69.6$\pm$2.9 \\
        CEM + Progress-Aware & 98.8 & 88.0 & 97.6 & 69.2 & 88.4$\pm$2.1 & 99.6 & 57.2 & 100.0 & 62.4 & 79.8$\pm$0.6 & 97.6 & 32.4 & 100.0 & 68.0 & 74.5$\pm$2.1 \\
        Action-Proposal Beam & 99.6 & 93.2 & 100.0 & 99.6 & 98.1$\pm$0.7 & 100.0 & 77.6 & 98.0 & 98.4 & 93.5$\pm$1.5 & 100.0 & 60.8 & 97.6 & 98.4 & 89.2$\pm$1.4 \\
        LeShell (w/o $\sqrt{d_z}\;\ell_2$) & 99.6 & 92.0 & 100.0 & 98.8 & 97.6$\pm$1.1 & 100.0 & 76.0 & 100.0 & 97.2 & 93.3$\pm$1.4 & 100.0 & 67.6 & 100.0 & 97.2 & 91.2$\pm$0.8 \\
        \textbf{LeShell (ours)} & 99.6 & 94.4 & 100.0 & 99.6 & \textbf{98.4$\pm$1.1} & 100.0 & 79.2 & 100.0 & 97.2 & \textbf{94.1$\pm$0.9} & 100.0 & 69.6 & 100.0 & 97.6 & \textbf{91.8$\pm$1.7} \\
        \midrule
        \multicolumn{16}{@{}l}{\emph{Search-budget sensitivity (Figure~\ref{fig:analysis}a--c)}} \\
        Mixture $K = 1$ ($B{=}1, m{=}1$; 5 calls) & 100.0 & 81.2 & 94.8 & 100.0 & 94.0$\pm$1.8 & 100.0 & 65.6 & 96.4 & 97.6 & 89.9$\pm$1.0 & 100.0 & 54.0 & 96.4 & 100.0 & 87.6$\pm$1.5 \\
        Mixture $K = 2$ ($B{=}2, m{=}2$; 30 calls) & 100.0 & 89.6 & 99.2 & 100.0 & 97.2$\pm$1.6 & 100.0 & 72.0 & 100.0 & 99.2 & 92.8$\pm$1.3 & 100.0 & 65.6 & 99.6 & 99.6 & 91.2$\pm$1.6 \\
        Mixture $K = 8$ ($B{=}4, m{=}2$; 232 calls) & 99.2 & 92.4 & 100.0 & 99.6 & 97.8$\pm$0.8 & 100.0 & 70.8 & 100.0 & 97.2 & 92.0$\pm$2.2 & 100.0 & 65.2 & 100.0 & 98.0 & 90.8$\pm$1.4 \\
        Mixture $K = 16$ ($B{=}4, m{=}2$; 464 calls) & 100.0 & 91.2 & 100.0 & 99.6 & 97.7$\pm$0.8 & 100.0 & 72.4 & 100.0 & 98.0 & 92.6$\pm$1.3 & 100.0 & 66.4 & 100.0 & 98.0 & 91.1$\pm$0.5 \\
        Root branches $B = 1$ ($m{=}2$; 32 calls) & 100.0 & 90.8 & 100.0 & 99.2 & 97.5$\pm$1.3 & 100.0 & 75.6 & 100.0 & 97.6 & 93.3$\pm$2.1 & 100.0 & 63.2 & 100.0 & 98.0 & 90.3$\pm$2.3 \\
        Root branches $B = 2$ ($m{=}2$; 60 calls) & 99.6 & 91.6 & 100.0 & 99.6 & 97.7$\pm$1.4 & 100.0 & 79.2 & 100.0 & 97.6 & 94.2$\pm$1.8 & 100.0 & 68.8 & 100.0 & 98.0 & 91.7$\pm$1.0 \\
        Per-group width $m = 1$ ($B{=}4$; 68 calls) & 99.6 & 94.4 & 99.6 & 99.6 & 98.3$\pm$0.7 & 100.0 & 78.0 & 100.0 & 98.0 & 94.0$\pm$1.5 & 100.0 & 68.0 & 100.0 & 99.2 & 91.8$\pm$1.0 \\
        Per-group width $m = 4$ ($B{=}4$; 212 calls) & 100.0 & 92.8 & 100.0 & 99.6 & 98.1$\pm$1.0 & 100.0 & 79.2 & 100.0 & 98.0 & 94.3$\pm$1.3 & 100.0 & 68.0 & 100.0 & 98.0 & 91.5$\pm$1.8 \\
        \midrule
        \multicolumn{16}{@{}l}{\emph{Search strategy, structure, covariance, and reproducibility (Figure~\ref{fig:analysis}d \& Section~\ref{sec:exp-analysis})}} \\
        No-search MAP (5 calls) & 99.2 & 88.0 & 93.6 & 100.0 & 95.2$\pm$0.6 & 99.6 & 73.2 & 95.2 & 98.8 & 91.7$\pm$1.7 & 98.8 & 62.8 & 94.8 & 100.0 & 89.1$\pm$1.4 \\
        Proposal Shooting (120 calls) & 98.8 & 90.4 & 100.0 & 99.6 & 97.2$\pm$1.0 & 100.0 & 70.8 & 100.0 & 96.4 & 91.8$\pm$0.9 & 99.6 & 69.6 & 100.0 & 96.0 & 91.3$\pm$1.8 \\
        Warm-CEM (120 calls) & 98.8 & 91.2 & 83.6 & 98.8 & 93.1$\pm$1.8 & 100.0 & 79.2 & 100.0 & 94.4 & 93.4$\pm$1.2 & 99.6 & 69.2 & 100.0 & 94.8 & 90.9$\pm$0.7 \\
        Warm-CEM (2,000 calls) & 100.0 & 91.6 & 86.4 & 97.6 & 93.9$\pm$2.4 & 100.0 & 67.2 & 97.6 & 81.2 & 86.5$\pm$2.2 & 100.0 & 63.2 & 99.2 & 87.2 & 87.4$\pm$1.7 \\
        Ungrouped beam (global top-8) & 100.0 & 94.4 & 100.0 & 99.2 & 98.4$\pm$0.8 & 100.0 & 76.8 & 100.0 & 97.6 & 93.6$\pm$2.6 & 100.0 & 68.8 & 100.0 & 98.4 & 91.8$\pm$1.8 \\
        Diagonal proposal ($\alpha = 0$) & 100.0 & 93.6 & 98.8 & 100.0 & 98.1$\pm$0.4 & 100.0 & 71.6 & 100.0 & 99.2 & 92.7$\pm$1.8 & 100.0 & 67.6 & 100.0 & 100.0 & 91.9$\pm$1.1 \\
        LeShell (independent planner seed) & 100.0 & 91.2 & 100.0 & 99.6 & 97.7$\pm$1.0 & 100.0 & 78.8 & 100.0 & 98.8 & 94.4$\pm$0.7 & 100.0 & 69.6 & 100.0 & 99.6 & 92.3$\pm$1.5 \\
        \bottomrule
    \end{tabular}}
\end{table*}

\subsection{Per-Task Ablation Breakdown and Budget Selection}
\label{app:ablation-detail}

We compared nine $(K, B, m)$ settings on the 8\% validation split (600 episodes each, 50 per task at each of three offsets).
We chose $(4, 4, 2)$ as the default for all four tasks because it achieved the highest strict-budget success rate (87.17\%).

%%%%%%%%%%%%%%%%%%%%%%%%%%%%%%%%%%%%%%%%%%%%%%%%%%%%%%%%%%%%%%%%%%%%%%%%%%%%%%%

\end{document}